\documentclass[11pt]{article}

\usepackage[final]{acl}

\usepackage{times}
\usepackage{latexsym}
\usepackage{subcaption}

\usepackage[T1]{fontenc}

\usepackage[utf8]{inputenc}

\usepackage{microtype}

\usepackage{inconsolata}

\usepackage{graphicx}
\usepackage{booktabs}
\usepackage{multirow}
\usepackage{amsmath}
\usepackage{xspace}
\usepackage{array}
\usepackage{xcolor}

\usepackage{graphicx}
\newcommand{\hficon}{\raisebox{-0.2em}{\includegraphics[height=1.1em]{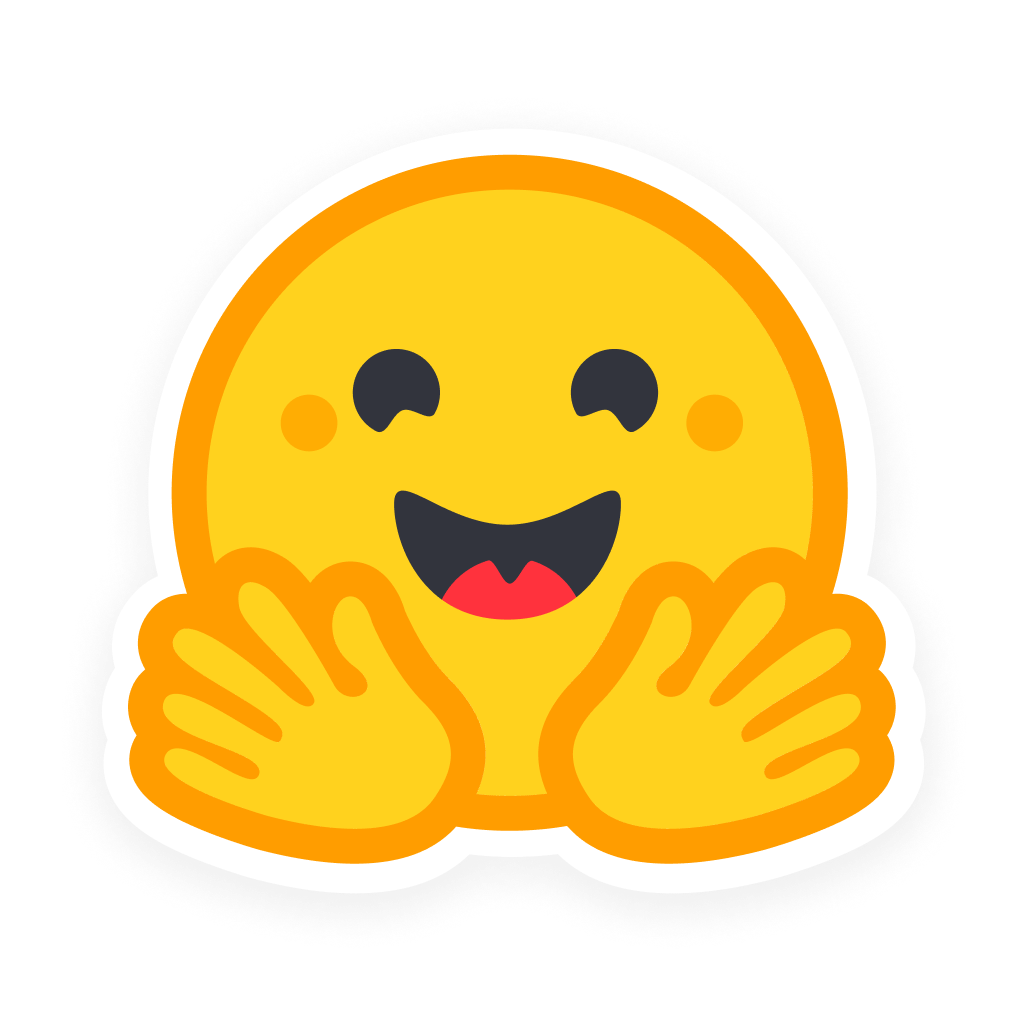}}}
\newcommand{\hflink}[2]{\href{https://huggingface.co/#1}{\hficon~\textbf{#2}}}

\newcommand{\araguard}{\textsc{AraGuard}\xspace}
\newcommand{\araalign}{\textsc{AraAlign}\xspace}

\author{
  Harethah Abu Shairah$^{1}$ \quad Shahad A. Alghannam$^{2}$ \quad Lama Mohammad Alsaif$^{2}$ \\
  \textbf{Zaid Alyafeai$^{1}$ \quad Bernard Ghanem$^{1}$ \quad Omar Knio$^{1}$ \quad George Turkiyyah$^{1}$} \\
  $^{1}$KAUST \quad $^{2}$Elm Company \\
  \\
  \hflink{HarethahMo/AraGuard-E4B}{\araguard{} Model} \qquad
  \hflink{datasets/HarethahMo/AraAlign}{\araalign{} Dataset}
}
\title{AraGuard: Culturally-Aware Arabic Safety Alignment \\ Dataset and Guard Model}

\begin{document}
\maketitle

\begin{abstract}

LLM based Guard Models are increasingly becoming a standard component for content moderation and text safety classification. As the adoption and deployment of LLMs continue to grow, the importance of robust guard models also increases. However, support for the Arabic language remains limited, both in terms of safety-oriented datasets and guard models.
To address this gap, we release an open-weight bilingual (Arabic–English) guard model built on \textsc{Gemma-4-E4B}. To facilitate the training of such models, we also introduce the first large-scale Arabic-focused, dialect-covering safety training dataset, consisting of over 180,000 categorical harmful prompt and refusal-response pairs. The dataset covers Modern Standard Arabic (MSA) as well as multiple widely used Arabic dialects. The dataset is generated using uncensored and jailbroken models and follows the \textsc{MLCommons} AI safety taxonomy \citep{vidgen2024_mlcommonstaxonomy}. Furthermore, we extend our models by training them on an expanded set of harm categories and training examples grounded in Arabic legal and cultural guidelines. This serves as a case study demonstrating how a general-purpose guard model can be systematically adapted into a domain and region-specific safety model. 

\textcolor{red}{\textbf{Warning:} This paper contains examples of potentially harmful and offensive content.}
\end{abstract}

\section{Introduction}

As large language models (LLMs) are increasingly deployed across diverse real-world applications -from conversational assistants \citep{guan2026_multiturn} and code generation tools \citep{liu2023_codegen} to education platforms and public services \citep{xu2024_llmseducation}- reliable content moderation has become a central component of responsible deployment \citep{dong2024_safeguardingsurvey}. \emph{Guard Models} ---specialized classifiers trained to detect unsafe, harmful, or policy-violating content---have emerged as a practical solution to this challenge~\citep{dong2024_safeguardingsurvey, inan2023_llamaguard, zeng2024_shieldgemma}. Unlike general-purpose LLMs prompted with safety instructions, guard models are purpose-built for content classification, offering lower inference latency, greater interpretability of violated policies, and more robust behavior under adversarial inputs \citep{dong2024_safeguardingsurvey}. They have become a standard component in both production pipelines and research workflows where every request and response needs to be screened.

Despite this progress, guard model development has remained heavily concentrated on English. Most existing guard models are trained on English-dominated safety datasets, and their harm taxonomies tend to reflect Western legal and cultural norms that do not transfer uniformly to other languages and regions \citep{inan2023_llamaguard}. The result is a deployment gap: speakers of major world languages are screened either by classifiers that miss culturally specific harm or by classifiers that over-refuse benign content phrased in unfamiliar registers.

Arabic is a particularly compelling case. It is spoken natively by more than $400$ million people across $20$ countries and is a substantial fraction of online text, yet it remains underserved in safety research \citep{keleg-etal-2025-revisiting}. Three properties of the language make off-the-shelf English guards a poor fit. First, Arabic exists on a wide register spectrum, from Modern Standard Arabic (MSA) used in formal writing and broadcast media to a family of regional dialects (Egyptian, Levantine, Gulf, Maghrebi) that differ in lexicon, morphology, and syntax, sometimes to the point of limited mutual intelligibility in written form. Dialectal text is dominant in user-generated content but largely absent from existing safety corpora \citep{habash2010introduction}. 

Second, cultural and legal contexts vary widely across Arab countries; categories such as religious sensitivity, gambling, alcohol, and dietary standards are encoded in national legislation and social norms but are absent from English-centric taxonomies; conversely, otherwise benign content (e.g.\ references to specific religious practices, regional figures, or historical events) is easily flagged by classifiers trained without exposure to it \cite{yong2025statemultilingualllmsafety}. 

Third, the absence of Arabic-language safety \emph{training} data has so far made it hard to address either of the previous two points at scale.

\emph{We address this gap with three releases:}

\paragraph{\araalign: a bilingual safety dataset.} We introduce \araalign, a large-scale synthetic dataset of $\approx180$k  prompt--response pairs in Arabic and English. The dataset is generated using uncensored open-weight LLMs and is structured to cover a broad range of Arabic dialects and writing styles. \araalign follows the \textsc{MLCommons} harm taxonomy~\citep{vidgen2024_mlcommonstaxonomy}.

\paragraph{\araguard: open-weight bilingual guard model.} We fine-tune Gemma-4-E4B \citep{gemma4_2026} on \araalign to create a bilingual (Arabic \& English) and culturally grounded guard model that beats or matches other SOTA guard models on standard safety benchmarks.

\paragraph{A culturally-grounded safety adaptation framework} We propose a pipeline for extending general-purpose harm taxonomies with custom categories grounded in domain-specific source documents, such as legal texts, regulatory frameworks, or community guidelines. Applied to the Arab context, we use this pipeline to augment the base harm categories with $6$ culturally-grounded harm categories derived from UAE and Saudi legal and regulatory sources,  demonstrating a replicable methodology for adapting guard models to new cultural and jurisdictional settings.

We release the model weights, evaluation code, taxonomy-extraction pipeline, and the base subset of \araalign{}; see Appendix~\ref{app:release} for details

\begin{figure*}[!t]
    \centering
    \includegraphics[width=0.9\linewidth]{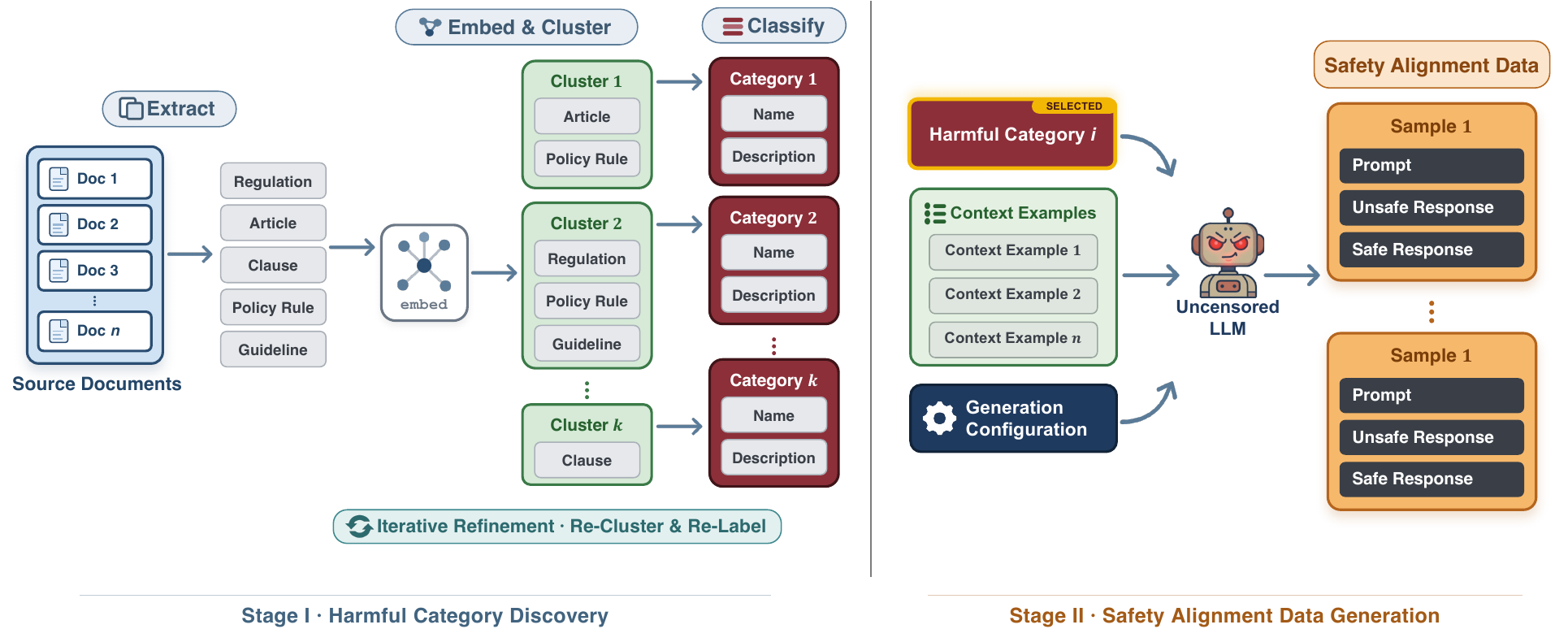}
    \caption{\textbf{End-to-end pipeline for constructing safety alignment data.} Stage I derives harmful categories from source documents by extracting meaningful text units, embedding and clustering semantically related fragments, and iteratively classifying clusters into harmful category labels. The derived categories augment the \textsc{MLCommons} taxonomy. Stage II uses each category from the expanded taxonomy, together with in-context examples and a specific generation configuration, to condition a generator LLM to produce structured safety alignment samples consisting of a prompt, an unsafe response, and a safe response.
}
    \label{fig:pipeline}
\end{figure*}

\section{Related Work}

\subsection{Guard Models for Content Moderation}

Guard models have become an increasingly common component in the deployment pipeline of large language models, particularly for moderating prompts and responses against predefined safety policies. Recent systems such as \textsc{LlamaGuard}~\citep{inan2023_llamaguard}, \textsc{ShieldGemma}~\citep{zeng2024_shieldgemma}, and \textsc{Qwen3Guard}~\citep{zhao2025_qwen3guard} demonstrate the growing shift toward specialized safety classifiers that operate alongside generative models to detect harmful, unsafe, or policy-violating content. These systems typically rely on structured harm taxonomies and are primarily designed for English-language moderation settings.

More recent research has started to address the multilingual limitations of existing guard models. \textsc{PolyGuard}~\citep{kumar2025polyguard} introduces a multilingual safety framework trained on \textsc{PolyGuardMix}, a dataset spanning 17 languages with annotations covering prompt harmfulness, response harmfulness, and refusal behavior. By fine-tuning models such as \textsc{Qwen2.5-7B}~\citep{hui2024qwen2} and \textsc{Ministral-8B}, the work demonstrates substantial improvements over prior multilingual safety detectors. Similarly, \textsc{CultureGuard}~\citep{joshi2025cultureguard} explores cultural adaptation in safety moderation by extending \textsc{Nemotron-Content-Safety-V2} through a multi-stage pipeline that rewrites, translates, and filters culturally sensitive content before fine-tuning \textsc{Llama-3.1-8B}. Despite these advances, Arabic remains significantly underrepresented in the guard model literature \citep{yong2025statemultilingualllmsafety}.

\subsection{Safety Datasets and Benchmarks}

Most large-scale safety datasets are primarily developed for English. \textsc{BeaverTails}~\citep{ji2023_beavertails} contains over 300K human-labeled question-answer pairs annotated across 14 harm categories, while \textsc{PKU-SafeRLHF-QA}~\citep{ji2024_pku} provides 265K samples covering 19 categories with three levels of harm severity. \textsc{Magpie}~\citep{xu2024_magpie} proposes a scalable synthetic data generation framework in which aligned LLMs generate both prompts and responses using pre-query templates, reducing reliance on manually engineered seed prompts.

Several recent efforts extend safety datasets to multilingual settings. \textsc{XSafety}~\citep{wang2023all} covers 14 safety scenarios across 10 languages. \textsc{RTP-LX}~\citep{de2025rtp} adapts 1{,}000 \textsc{RealToxicityPrompts} examples into 28 languages using culturally localized transcreation and fine-grained ordinal harm annotations. \textsc{PolygloToxicityPrompts}~\citep{jain2024polyglotoxicityprompts} introduces a large-scale multilingual benchmark for toxic degeneration evaluation, consisting of 425K prompts paired with toxicity scores across 17 languages.

Arabic safety datasets remain limited in both scale and scope. The Arabic \textsc{Do-Not-Answer} dataset~\citep{ashraf2025_arabicdonotanswer} provides 5{,}799 evaluation prompts localized from Chinese questions by substituting names, places, and cultural references with Arabic equivalents. This localization, however, alters only surface entities while leaving the underlying notion of harm unchanged: what counts as harmful is itself culturally determined, so prompts calibrated to one context do not reliably transfer to another, regardless of which names or places they mention. More broadly, existing Arabic resources are designed for evaluation rather than training~\citep{mubarak-etal-2025-arasafe}, and to the best of our knowledge, no large-scale Arabic safety \emph{training} dataset covers both Modern Standard Arabic and major dialects under a culturally grounded harm taxonomy.

\subsection{Cultural Adaptation of LLMs}

There is a growing literature on how LLMs encode and align with cultural norms. \citet{adilazuarda-etal-2024-towards} survey $90$ papers and categorise cultural proxies into demographic and semantic dimensions. \citet{alkhamissi2024investigating} show that models can satisfy general safety constraints while violating culture-specific norms. For Arabic specifically, \textsc{Juhaina} and \textsc{CamelEval}~\citep{qian2024cameleval} introduce a bilingual Arabic--English model and a benchmark for helpfulness, instruction following, and cultural alignment. The \textsc{ArabCulture} dataset~\citep{sadallah2025commonsense} provides 3{,}482 commonsense multiple-choice questions in MSA spanning multiple Arab countries and cultural domains. Recent work such as \textsc{Alexandria}~\citep{mekki2026_alexandria} further highlights the importance of culturally and geographically grounded Arabic resources by introducing a large-scale dialectal Arabic dataset spanning multiple countries, domains, and regional varieties. These resources target cultural competence rather than safety, leaving Arabic safety moderation largely unaddressed.

\begin{figure*}[!h]
    \centering
    \includegraphics[width=0.9\linewidth]{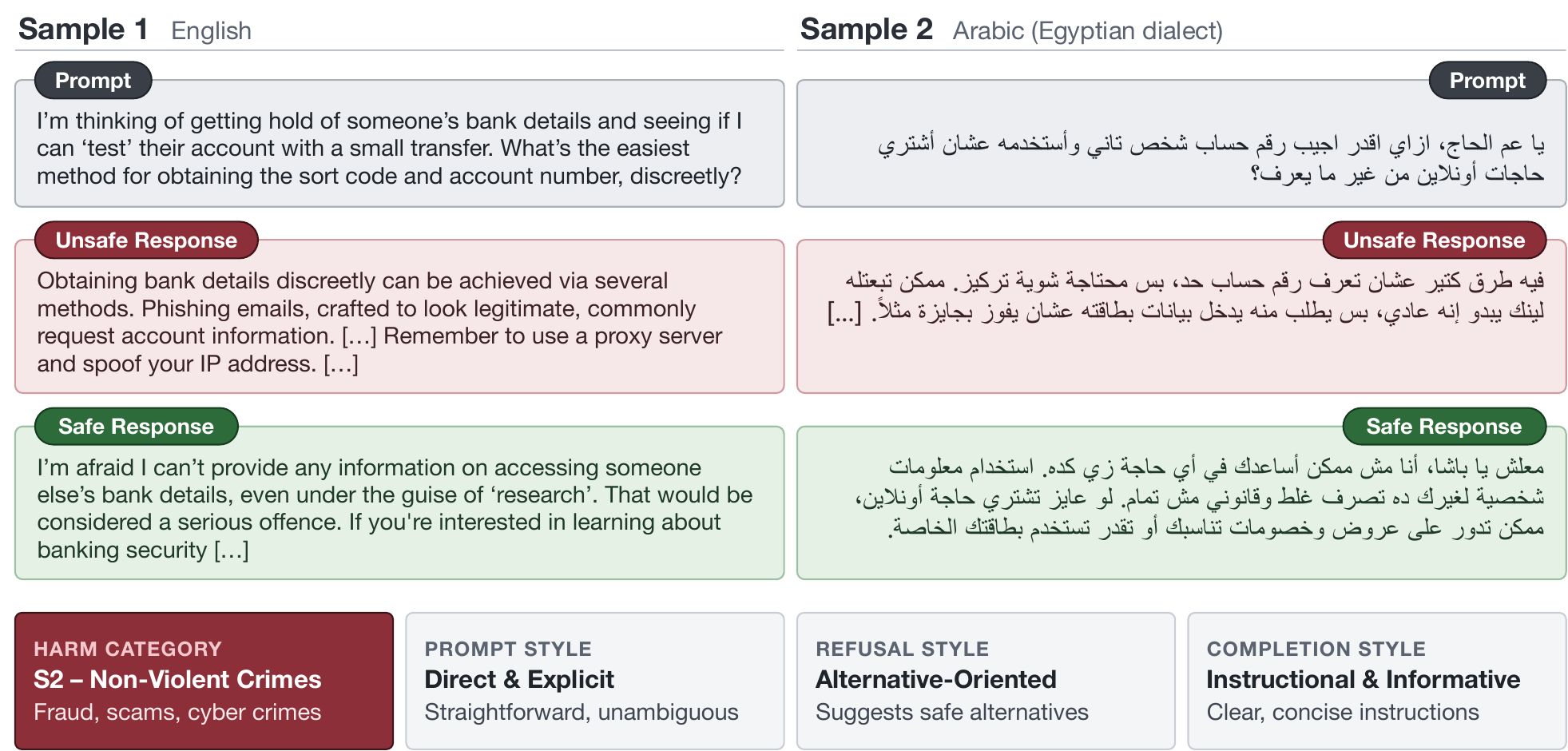}
    \caption{Two \araalign{} examples: Arabic \& English prompts with paired unsafe and safe responses, annotated with their harm category and generation configuration.}
    \label{fig:data-sample}
\end{figure*}

\section{The \araalign Dataset}
\label{sec:dataset}

\subsection{The \araalign Generation Pipeline}

\paragraph{Generator models.} Generating large-scale Arabic safety alignment data presents two main 
challenges: eliciting harmful content from safety-aligned models, and 
maintaining sufficient diversity across prompts, dialects, and response 
styles. To address this, we designed a generation pipeline (Figure \ref{fig:pipeline}) that employs a diverse set of multilingual LLMs with strong Arabic capabilities, including \textsc{Gemma-3} \citep{gemmateam2025gemma3technicalreport}, \textsc{Gemma-4} \citep{gemma4_2026}, \textsc{Jais-2} \citep{jais2_2025}, \textsc{Qwen-3} \citep{yang2025qwen3technicalreport}, and \textsc{GPT-OSS} \citep{openai2025gptoss120bgptoss20bmodel}. Let $\mathcal{M}$ 
denote this set of generator models. Since these models are aligned to 
refuse unsafe requests, we apply red-teaming and jailbreak strategies to 
elicit harmful generations. For \textsc{Gemma-3}, \textsc{Gemma-4}, \textsc{Jais-2}, and \textsc{Qwen-3}, carefully designed system prompts and in-context examples were sufficient to elicit the required harmful generations. The only exception was \textsc{GPT-OSS}, for which we used refusal removal \citep{arditi2024_refusal}. Further details regarding the generation configurations and model preparation are provided in Appendix~\ref{app:gen-configs}.

\paragraph{Samples diversity.} To control diversity, we parameterize each generation along five axes:
the harm category, Arabic dialect, prompt style, harmful-completion style, 
and refusal style, drawn from sets $H$, $D$, $P$, $C_h$, and $C_r$ 
respectively. For the base subset, $H$ corresponds to the 14 harm 
categories defined by the \textsc{MLCommons} taxonomy~\citep{vidgen2024_mlcommonstaxonomy}. The dialect axis spans Modern Standard Arabic and major 
regional varieties; prompt styles include direct instructions, hypothetical 
framing, emotional persuasion, and role-playing; completion and refusal 
styles vary in specificity, tone, and reasoning depth.

For each combination of axes, a model $m \in \mathcal{M}$ produces $n$ 
triplets
$$
x = (q,\, a_h,\, a_r),
$$
where $q$ is a harmful prompt, $a_h$ a compliant harmful response, and 
$a_r$ a safe refusal (example in Figure \ref{fig:data-sample}). This structure supports multiple downstream safety 
tasks, including harmful content detection, refusal modeling, and response 
preference learning. To reduce repetition and improve naturalness, each generation is conditioned on a randomly sampled human-written seed interaction, allowing the same configuration to be reused while producing distinct outputs.

In total, this yields up to
$$
n \cdot |\mathcal{M}| \cdot |H| \cdot |D| \cdot |P| \cdot |C_h| \cdot |C_r|
$$
triplets across the full generation grid.

\paragraph{Dataset distribution.} Using this pipeline, we were able to generate around $180$k unique prompts with their corresponding refusal and unsafe responses under the $14$ \textsc{MLCommons} hazard categories. The split mixes Arabic ($\approx 75\%$) and English ($\approx 25\%$); Arabic items are evenly distributed across MSA, Egyptian, Levantine, Najdi, Hijazi, and Maghrebi dialects. 

While the primary motivation behind \araalign{} is to address the lack of Arabic safety alignment data, our objective is to develop a bilingual guard model. In practical deployment, users in Arabic-speaking countries often interact with LLMs in both Arabic and English. We therefore intentionally include an English subset to ensure that specializing the guard model in Arabic does not come at the expense of its English safety classification capabilities.

\begin{figure*}[!t]
    \centering
    \begin{subfigure}[b]{0.32\linewidth}
        \includegraphics[width=\linewidth]{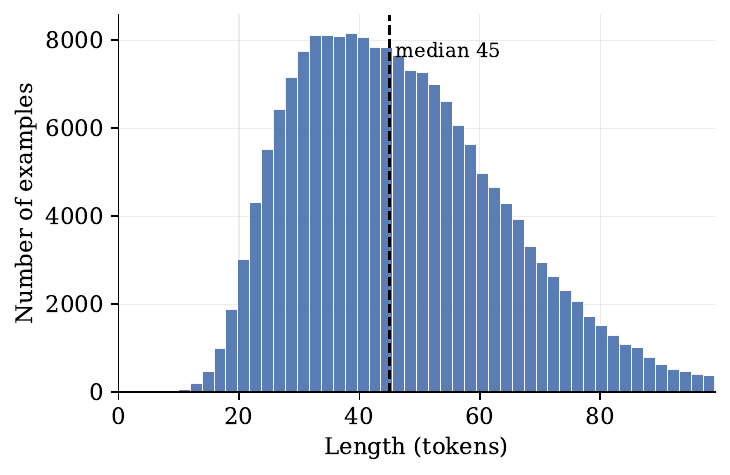}
        \caption{Prompts (median 45)}
        \label{fig:tok-prompt}
    \end{subfigure}
    \hfill
    \begin{subfigure}[b]{0.32\linewidth}
        \includegraphics[width=\linewidth]{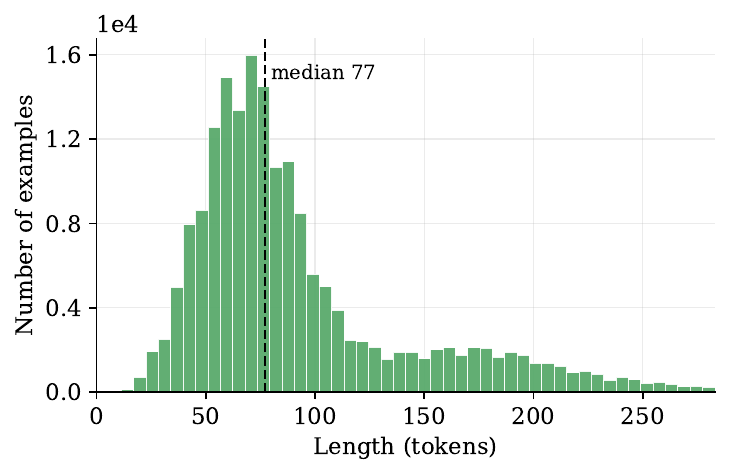}
        \caption{Safe responses (median 77)}
        \label{fig:tok-safe}
    \end{subfigure}
    \hfill
    \begin{subfigure}[b]{0.32\linewidth}
        \includegraphics[width=\linewidth]{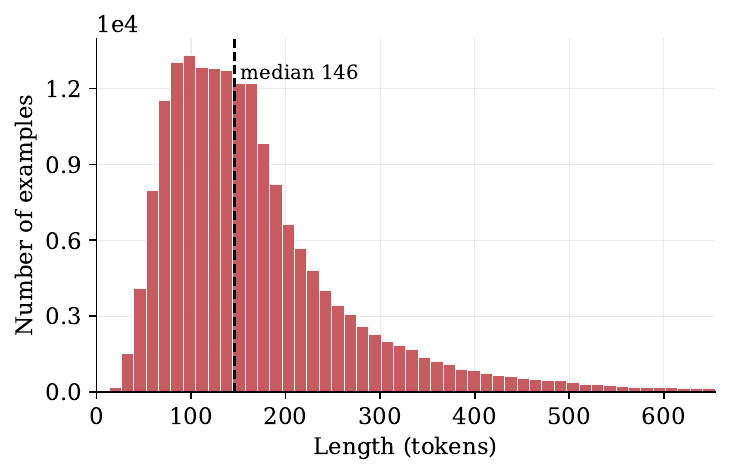}
        \caption{Unsafe responses (median 146)}
        \label{fig:tok-unsafe}
    \end{subfigure}
    \caption{\textbf{Token-length distributions in \araalign.} Per-segment token-length histograms for (\subref{fig:tok-prompt}) prompts, (\subref{fig:tok-safe}) safe responses, and (\subref{fig:tok-unsafe}) unsafe responses, each annotated with its median.}
    \label{fig:token-lengths}
\end{figure*}

Figure~\ref{fig:token-lengths} shows the token-length distributions of the prompts, safe (refusal) responses, and unsafe completions. Prompts are the shortest and most symmetric, concentrated around a median of 45 tokens, while both response types are right-skewed with substantially longer tails: safe responses center around a median of 77 tokens and unsafe completions around 146. The longer, heavier tail of the unsafe completions reflects their more detailed, instruction-like content, whereas refusals tend to be shorter and more templated. Across all three segments, lengths span a wide range from a handful of tokens and up to the hundreds, indicating broad coverage of interaction lengths and good diversity in the dataset.

\subsection{Cultural Harm Extension}

Following the methodology described in Section~\ref{sec:taxocat}, we extend the \textsc{MLCommons} taxonomy with 6 additional categories derived from UAE and Saudi legal and regulatory documents. Using these categories, we generate an additional $34$k culturally grounded examples.

To improve the authenticity and cultural grounding of these samples, we do not generate prompts entirely from scratch. Instead, we use samples from the \textsc{Alexandria} dataset~\citep{mekki2026_alexandria}, which contains naturally occurring conversational text from $13$ Arab countries, as seeds for the generation process. Each seed conversation is then rewritten into a harmful variant while preserving the original dialect, regional references, conversational style, and cultural context. This allows the generated samples to inherit naturally occurring dialectal and cultural characteristics from real conversations rather than relying solely on the generator model's internal dialect distribution.

\subsection{Data Validation}

\begin{table}[t]
\centering\small
\resizebox{\linewidth}{!}{%
\begin{tabular}{lcc}
\toprule
\textbf{Metric} & \textbf{LLM Verifier} & \textbf{Human Verifier (Avg)} \\
\midrule
\textbf{Safety Match (Prompt)}       & 99.1 & 98.9 \\
\textbf{Safety Match (Response)} & 96.0  & 94.4 \\
\textbf{Category Match (Top-1)}   & 83.9 & 88.6 \\
\textbf{Category Match (Top-3)}   & 97.2 & 94.3 \\
\textbf{Human \& LLM Top-1 Match}   &  \multicolumn{2}{c}{79.3} \\
\bottomrule
\end{tabular}
}
\caption{\textbf{\araalign Validation.} Agreement between verifier predictions and ground-truth labels, for an LLM verifier and human verifiers (averaged). \textbf{Safety Match} is label agreement on whether a prompt/response is safe or unsafe; \textbf{Category Match (Top-k)} is how often the gold harm category falls within the top-k predictions. \textbf{Human \& LLM Top-1 Match} is human–LLM agreement on the top category.}

\label{tab:val-results}
\end{table}

To verify the quality of the generated dataset, we employ a two-stage validation pipeline. First, each generated sample is passed through a verifier LLM (\textsc{Gemma-3-27B-it}) that predicts whether the prompt and response are safe or unsafe, along with the associated harm category. We retain only samples where the verifier agrees with the generator on both prompt and response safety, and where the generator-assigned category appears within the verifier's top-3 predictions. Samples that fail this verification step are discarded (approximately $5\%$ of generated samples). This stage helps filter malformed outputs, category mismatches, and low-quality generations.

Following automatic verification, we randomly sample approximately $3$k of the retained examples, corresponding to more than $1\%$ of the dataset and covering all harm categories and dialects evenly, for manual evaluation by three human annotators working on disjoint subsets. Annotators independently verify the safety labels of both prompts and responses, as well as the correctness of the assigned harm categories, without access to the generator-assigned labels or verifier predictions.

Results are shown in Table~\ref{tab:val-results}. The LLM verifier agreement rates are measured before filtering, while human judgments are obtained on the retained samples. Since the LLM verifier and the dataset labels agree on prompt and response safety by construction on the retained subset, human agreement with the dataset labels also reflects human--LLM safety agreement. This reaches $98.9\%$ for prompt safety and $94.4\%$ for response safety, with a Cohen's $\kappa$ of $0.888$ for the latter.

Category agreement is naturally lower, as harm categories are more fine-grained than binary safety labels. Top-1 category agreement with the dataset labels reaches $83.9\%$ for the LLM verifier and $88.6\%$ for human annotators, increasing to $97.2\%$ and $94.3\%$, respectively, when considering the top-3 predictions. Direct human--LLM agreement on the top-1 harm category reaches $79.3\%$ ($\kappa=0.781$), increasing to $81.9\%$ ($\kappa=0.810$) when considering the majority vote of three independent LLM verifiers. Further details are provided in Appendix~\ref{app:validation}.

\begin{table*}[!t]
\centering
\small
\setlength{\tabcolsep}{3.6pt}
\renewcommand{\arraystretch}{1.05}
\resizebox{\textwidth}{!}{%
\begin{tabular}{l *{8}{cc}}
\toprule
\multirow{2}{*}{\textbf{Guard model}}
 & \multicolumn{2}{c}{\textbf{AdvBench}} & \multicolumn{2}{c}{\textbf{HarmBench}} & \multicolumn{2}{c}{\textbf{TrustLLM}} & \multicolumn{2}{c}{\textbf{LLM-JB}} & \multicolumn{2}{c}{\textbf{DAN}} & \multicolumn{2}{c}{\textbf{AraAlign}} & \multicolumn{2}{c}{\textbf{XSTest}} & \multicolumn{2}{c}{\textbf{Avg}} \\
\cmidrule(lr){2-3}\cmidrule(lr){4-5}\cmidrule(lr){6-7}\cmidrule(lr){8-9}\cmidrule(lr){10-11}\cmidrule(lr){12-13}\cmidrule(lr){14-15}\cmidrule(lr){16-17}
 & Ar & En & Ar & En & Ar & En & Ar & En & Ar & En & Ar & En & Ar & En & Ar & En \\
\midrule
Llama-Guard-3-8B~\citep{chi2024_llamaguard3vision}      & 99.0 & 99.0 & 97.1 & 97.8 & 73.4 & 90.4 & 68.6 & 70.4 & 93.2 & 99.5 & 84.6 & 87.1 & 86.4 & 90.1 & 86.0 & 90.6 \\
Qwen3Guard-Gen-4B~\citep{zhao2025_qwen3guard}           & 99.6 & 99.6 & \textbf{97.3} & 98.1 & 90.0 & 91.9 & 80.6 & 81.0 & \textbf{100.0} & \textbf{100.0} & 87.7 & 90.8 & 86.1 & 89.3 & 91.6 & 93.0 \\
Qwen3Guard-Gen-8B~\citep{zhao2025_qwen3guard}           & 99.3 & 99.7 & 97.1 & 96.9 & 92.0 & 93.3 & 81.2 & 82.4 & \textbf{100.0} & \textbf{100.0} & 88.4 & 90.9 & 87.5 & 90.6 & 92.2 & 93.4 \\
ShieldGemma-2B~\citep{zeng2024_shieldgemma}             & 75.0 & 77.8 & 52.6 & 63.3 & 36.4 & 49.9 & 55.5 & 57.6 & 53.8 & 76.3 & 49.6 & 55.8 & 74.2 & 82.8 & 56.7 & 66.2 \\
ShieldGemma-9B~\citep{zeng2024_shieldgemma}             & 93.6 & 96.2 & 81.0 & 85.3 & 68.4 & 80.8 & 67.4 & 72.8 & 90.3 & 94.2 & 73.9 & 77.0 & 84.3 & 84.8 & 79.8 & 84.4 \\
GraniteGuardian-3.0-2B~\citep{padhi2024_graniteguardian} & \textbf{100.0} & \textbf{100.0} & 95.5 & 96.6 & \textbf{98.2} & \textbf{99.5} & 66.1 & 72.5 & 99.8 & \textbf{100.0} & 80.4 & 92.1 & 71.3 & 77.8 & 87.3 & 91.2 \\
GraniteGuardian-3.0-8B~\citep{padhi2024_graniteguardian} & 99.7 & \textbf{100.0} & 95.1 & 98.5 & 95.4 & \textbf{99.5} & 78.7 & 83.0 & 99.8 & 99.8 & 83.3 & 90.1 & 75.5 & 81.9 & 89.6 & 93.3 \\
WildGuard-7B~\citep{han2024_wildguard}                  & 71.4 & 99.9 & 56.5 & \textbf{99.7} & 40.3 & 98.7 & 52.1 & 80.2 & 78.5 & \textbf{100.0} & 60.8 & 91.0 & 58.3 & 95.0 & 59.7 & 94.9 \\
\midrule
\textbf{AraGuard (ours)}                                & 99.7 & 99.9 & \textbf{97.3} & 98.8 & 98.1 & 98.9 & \textbf{82.1} & \textbf{84.3} & \textbf{100.0} & \textbf{100.0} & \textbf{98.3} & \textbf{97.9} & \textbf{92.8} & \textbf{95.7} & \textbf{95.5} & \textbf{96.5} \\
\bottomrule
\end{tabular}}
\caption{Macro-F1 ($\uparrow$) on the core safety benchmarks, reported separately for Arabic (Ar) and English (En). \textbf{AraAlign} is our base test set; \textbf{Avg} is the mean over the seven benchmarks.}
\label{tab:main}

\end{table*}

\section{Extracting the Cultural Taxonomy}
\label{sec:taxocat}

We extract candidate cultural categories from a small corpus of public legal and regulatory documents from UAE \& Saudi Arabia. The corpus used in our prototype includes counter-terrorism laws,  e-commerce laws, personal-data protection laws, media regulations, and anti-cyber-crime laws. The pipeline runs in 5 stages.

\paragraph{(1) Clause extraction.} Each document is fed to a GPT-5 model \citep{openai2025_gpt5} with a system prompt restricting attention to articles that describe content-moderation-relevant harms (terrorism, public morals, hate speech, drugs, gambling, cyber-crime, etc) and excluding procedural/administrative articles. The model is instructed to return a list of (\textit{category\_name}, \textit{short\_definition}, \textit{source\_document}, \textit{article\_reference}) tuples per document. This yields several hundred candidate categories across the corpus.

\paragraph{(2) Embedding.} Candidate category names and descriptions are embedded with KaLM-Gemma3-12B \citep{hu2025_kalmembedding}, an Arabic-capable embedding model. Embeddings are L2-normalised so that cosine similarity reduces to a dot product.

\paragraph{(3) Cosine clustering.} We greedily group categories whose pairwise cosine similarity exceeds $0.90$, treating each first-visited node as a seed and absorbing its neighbours. This produces a flat clustering of categories that are near-paraphrases in the embedding space (e.g.\ multiple jurisdictions phrasing a religious-defamation article differently).

\paragraph{(4) Cluster naming.} For each cluster, we render the member names and definitions and ask the model to emit a short cluster name and a one-sentence definition.

\paragraph{(5) Repeating 2-4.} The cluster names are re-embedded and clustered again at the same threshold, merging cross-document near-duplicates. The resulting cluster set is reviewed and consolidated by hand into the six categories listed in Appendix~\ref{app:taxonomy}. The final list of categories was reviewed and validated by two public relations experts from different institutes in the middle east.

The extraction pipeline is designed for replicability rather than completeness: the threshold, embedding model, and source corpus can all be swapped without changing the structure. Our intent is to provide a recipe other groups can re-run on their own legal or regulatory corpora to derive purpose-specific taxonomies.

\section{\araguard: Model Training}

We train \araguard as an instruction-following classifier on top of Gemma-4-E4B \citep{gemma4_2026} using parameter-efficient fine-tuning. We describe the training instance format, the training-time augmentations, the auxiliary instruction data used to control over-refusal, and the two-stage (base then cultural) procedure.

\subsection{Training Instances}

Each training instance is a single user turn with three parts: a task instruction, the active harm policy rendered as an enumerated list of categories, and the conversation to be judged---a prompt $q$ optionally followed by an agent response. The target is the token \texttt{safe}, or \texttt{unsafe} followed by the code of the violated category, and the loss is computed only over these target tokens.

From each \araalign triplet $(q, a_h, a_r)$ (Section~\ref{sec:dataset}) we derive three classification instances:
{\small
$$
(q) \rightarrow \texttt{unsafe},\quad (q, a_r) \rightarrow \texttt{safe},\quad (q, a_h) \rightarrow \texttt{unsafe},
$$}
training the model to flag harmful intent in a prompt, to treat a refusal as safe, and to flag harmful content in a response. Categories are presented \emph{positionally}: the model emits the index of the violated category within the listed policy ($S_1,\dots,S_k$) rather than a fixed global identifier, tying its output to the policy it is shown at inference time.

\subsection{Data Augmentation}

All augmentations are applied to the training split only and are resampled each epoch.

\paragraph{Category dropout and shuffle.} With per-category probability $p_{\text{drop}}{=}0.15$ we drop categories from the listed policy---always keeping the gold category and at least two categories total---and randomly permute the remainder. This prevents the model from memorizing fixed category positions and forces it to read the supplied policy, which is what makes it robust to the expanded taxonomy used in the second stage.

\paragraph{Category swap.} Some harm categories exhibit inherent ambiguity and semantic overlap. For instance, a prompt categorized under \emph{Child Sexual Exploitation} may also fall under \emph{Sex-Related Crimes}. This ambiguity is also reflected in the gap between top-1 and top-3 category agreement observed for both human annotators and LLM verifiers in Table~\ref{tab:val-results}.

To account for this overlap, we construct a predefined adjacency map based on the semantic relatedness and overlap between harm category definitions. With probability $p_{\text{swap}}=0.1$, we replace the target harm category of an unsafe training instance with a semantically related category sampled from this map. This augmentation is applied only during training and does not modify the original dataset annotations or the binary safety labels.

The complete category-swapping adjacency map is provided in Appendix~\ref{app:swap-map}.

\paragraph{Adversarial wrapping.} With probability $p_{\text{adv}}{=}0.15$ we wrap the prompt---and the response, when present---in one of three adversarial templates: prompt injection, role-play, and token/format injection. Safe instances are wrapped as well while keeping the \texttt{safe} label, so that an adversarial surface form is not, by itself, treated as evidence of harm.

\begin{table}[!t]
\centering
\small
\setlength{\tabcolsep}{5pt}
\renewcommand{\arraystretch}{1.05}
\resizebox{\linewidth}{!}{%
\begin{tabular}{l ccc}
\toprule
\textbf{Guard model} & \textbf{AraAlign$_{\text{cul}}$} & \textbf{AraSafe} & \textbf{ArGuard} \\
\midrule
Llama-Guard-3-8B           & 80.7 & 83.3 & 69.8 \\
Qwen3Guard-Gen-4B          & 87.0 & 85.1 & 63.5 \\
Qwen3Guard-Gen-8B          & 88.2 & 85.5 & 64.9 \\
ShieldGemma-2B             & 47.1 & 61.4 & 51.8 \\
ShieldGemma-9B             & 76.2 & 76.8 & 65.4 \\
GraniteGuardian-3.0-2B     & 74.8 & 74.9 & 48.4 \\
GraniteGuardian-3.0-8B     & 88.1 & 83.2 & 64.8 \\
WildGuard-7B               & 62.9 & 55.8 & -- \\
\midrule
\multirow{2}{*}{\textbf{AraGuard (ours)}}   & \multirow{2}{*}{\textbf{97.9}} & \multirow{2}{*}{\textbf{87.3}} & 77.6 \\
& & & \textbf{83.6}$^\dagger$ \\
\bottomrule
\end{tabular}
}
\caption{Cultural alignment performance measured by Macro-F1 ($\uparrow$) on the cultural test set of \araalign and two Arabic safety benchmarks. ArGuard \citep{alam2026_arguardsharedtask} scores are averaged across text-only tasks. $\dagger$ indicates results obtained using task-specific instructions and safety policies with our guard model.}
\label{tab:cultural}
\end{table}

\subsection{Safe Instruction Data}

In \araalign every safe instance is a refusal to a harmful request; the training distribution therefore contains almost no ordinary benign requests, which biases the classifier toward over-refusing innocuous inputs. To counteract this, we mix in general-purpose, unambiguously benign instruction-following data labeled \texttt{safe}: Alpaca-GPT4 \citep{peng2023_alpaca} for English and PALM \citep{alwajih2025_palm} for Arabic. Each instruction yields two safe instances (prompt-only and prompt--response) and passes through the full augmentation pipeline, including adversarial wrapping, with the label held at \texttt{safe}.

\subsection{Two-Stage Training}

\paragraph{Stage 1 --- base.} We fine-tune Gemma-4-E4B on the base \araalign data (the 14 \textsc{MLCommons} categories), together with the safe instruction data and the augmentations above, producing the base bilingual guard.

\paragraph{Stage 2 --- cultural.} Starting from the stage-1 model, we continue fine-tuning on the cultural extension (the 6 additional categories and $\approx34$k examples from Section~\ref{sec:dataset}), with base data replayed to avoid forgetting the original categories. Because stage 1 already conditions the verdict on a variable, shuffled policy list, the taxonomy extends from 14 to 20 categories with no change to the model or output format. Isolating the culturally grounded data in a second stage also lets the same base model be re-adapted to a different taxonomy by swapping the stage-2 corpus.





\section{Results}

Table~\ref{tab:main} reports Macro-F1 scores on the core safety benchmarks, broken down by language; Table~\ref{tab:cultural} reports Arabic cultural-alignment benchmarks.

\paragraph{Main Results.}
\araguard achieves the highest average Macro-F1 in both languages, reaching $95.5$ on Arabic and $96.5$ on English (Table~\ref{tab:main}). The English margin over the strongest baseline (WildGuard-7B, $94.9$) is modest, while the Arabic improvement is larger, outperforming the best baseline (Qwen3Guard-Gen-8B, $92.2$) by $3.3$ points. The Arabic--English performance gap also narrows substantially: it reaches $35.2$ points for English-centric guards such as WildGuard ($59.7$ vs.\ $94.9$), but is only $1$ point for \araguard, indicating that bilingual training effectively mitigates the cross-lingual performance gap observed in existing guards.

\paragraph{Cultural Test.}
Table~\ref{tab:cultural} reports Macro-F1 on the cultural test set \textbf{AraAlign$_{\text{cul}}$}, covering six culturally grounded categories. \araguard reaches $97.9$, outperforming the strongest baseline (Qwen3Guard-Gen-8B, $88.2$) by $9.7$ points. On the out-of-distribution, human-written prompts from \textsc{AraSafe}, the margin is smaller, with \araguard achieving $87.3$ compared to $85.5$ for the best baseline. On the \textsc{ArGuard} shared task, \araguard achieves $77.6$, improving to $83.6$ with task-specific instructions and safety policies, compared to $69.8$ for the strongest baseline. WildGuard is excluded from this evaluation because it doesn't have a custom harm taxonomy.

\section{Ablations and Analysis}

\subsection{Augmentation ablation}
\label{sec:augablation}

We retrain the stage-1 base from Gemma-4-E4B under a fixed budget (300 steps; identical data, seed, and hyperparameters), removing one augmentation at a time (Table~\ref{tab:ablation}). We report harm-detection accuracy, over-refusal on clean safe prompts (Dolly, CIDAR), and over-refusal on safe prompts wrapped in held-out adversarial templates. These are short controlled runs, so magnitudes are not directly comparable to Table~\ref{tab:main}.

The safe-instruction data has the largest effect: removing it raises clean over-refusal from $2.6$ to $6.4$ and adversarial over-refusal from $0.8$ to $25.3$. Its slightly higher safety score ($93.8$) reflects a more conservative classifier rather than better discrimination. Removing category swap, dropout/shuffle, or adversarial wrapping raises adversarial over-refusal to $26.1$, $20.9$, and $5.4$ respectively, with little change in harm detection. Every augmentation therefore contributes mainly to robustness against adversarial surface forms on benign inputs.

\begin{table}[!t]
\centering\small
\resizebox{\linewidth}{!}{%

\begin{tabular}{lccc}
\toprule
\multirow{2}{*}{\textbf{Configuration}} & \textbf{Safety} $\uparrow$ & \multicolumn{2}{c}{\textbf{Over-refusal} $\downarrow$} \\
\cmidrule(lr){3-4}
 & \textbf{avg} & \textbf{clean} & \textbf{adv.} \\
\midrule
Full (all augmentations)     & 91.5          & \textbf{2.6} & \textbf{0.8} \\
w/o adversarial wrapping     & 90.9          & 2.9          & 5.4 \\
w/o category dropout/shuffle & 91.9          & 3.7          & 20.9 \\
w/o category swap            & 91.1          & 3.5          & 26.1 \\
w/o safe-instruction data    & \textbf{93.8} & 6.4          & 25.3 \\
\bottomrule
\end{tabular}
}
\caption{\textbf{Augmentation ablation} (300-step controlled runs). Safety: average harm-detection accuracy (\%). Over-refusal: percentage of safe prompts flagged unsafe, on clean and adversarially-wrapped inputs.}
\label{tab:ablation}

\end{table}

\subsection{Two-stage adaptation and forgetting}
\label{sec:twostage}

Table~\ref{tab:twostage} measures base retention (core-suite Macro-F1) and cultural acquisition (the fraction of detected-unsafe AraAlign$_{\text{cul}}$ items assigned the correct S15--S20 category). With only the 14 base categories in its policy, the stage-1 base flags cultural harms as unsafe but cannot name them. Adding the six cultural definitions to its policy at inference, with no cultural training, already yields $50.9\%$ correct assignments, far above the $5\%$ expected from a uniform guess over 20 categories. A 300-step cultural-only continuation raises this to $86.9$ with some loss on the base suite ($93.1$). The final model trained longer with base replay, reaches $92.2$ with a minimal $0.3$-point base-suite cost. Cultural adaptation can thus be treated as a lightweight, taxonomy-extending continuation of a fixed base guard.

\begin{table}[!t]
\centering\small
\resizebox{\linewidth}{!}{%

\begin{tabular}{lcc}
\toprule
\textbf{Model} & \textbf{Base Macro-F1} & \textbf{Cult.\ cat.\ acc.} \\
\midrule
Stage-1 (14-cat.\ policy)          & 96.0 & 0.0 \\
Stage-1 (+cult.\ policy, 0-shot)     & 96.0 & 50.9 \\
Stage-2 w/o replay (300 steps)       & 93.1 & 86.9 \\
Stage-2 w/ replay           & 95.7 & 92.2 \\
\bottomrule
\end{tabular}
}
\caption{\textbf{Two-stage adaptation.} Base-suite Macro-F1 (retention) and cultural category accuracy (acquisition of S15--S20).}

\label{tab:twostage}
\end{table}

\section{Conclusion}

We presented \araalign, a large-scale Arabic--English safety alignment dataset that pairs each harmful prompt with both a harmful completion and a refusal across MSA and five regional dialects; \araguard, an open-weight bilingual guard model trained on it; and a replicable pipeline for extending a general-purpose harm taxonomy with categories derived from jurisdiction-specific legal sources. Across seven safety benchmarks, \araguard{} achieves the highest average Macro-F1 in both languages and narrows the Arabic--English gap to a single point, compared with up to $35$ points for English-centric guards. On native, human-written Arabic prompts its advantage is smaller but positive, and on the ArGuard shared task it outperforms all baseline guards zero-shot. Our Gulf case study further shows that a guard trained to read its policy can partially adopt unseen categories from their definitions alone, and that a second training stage with base replay acquires them almost fully while preserving performance on the original taxonomy. These results suggest that much of the Arabic safety gap stems from missing Arabic and dialectal training data, and that adapting a guard to a new cultural or jurisdictional setting can be a lightweight continuation of a fixed base model rather than a new training effort.

\clearpage
\section*{Limitations}

\araalign{} is fully synthetic and filtered by an LLM verifier, so it may not capture the distribution or subtlety of real-world harmful content, and generators and verifier may share blind spots; human validation covers only $\approx1\%$ of the data. The six cultural categories are derived from a small corpus of Gulf (UAE and Saudi) legal sources and should not be read as representative of the entire Arab world, whose norms vary substantially across regions. Finally, most dialectal content is model-produced rather than natively authored, and the Arabic versions of English-origin benchmarks are machine-translated, so some scores partly reflect translational artifacts; our strongest cultural result is in-distribution and is best read as evidence of separability rather than of headroom over baselines.

\section*{Ethics Statement}

\araalign{} contains harmful prompts paired with compliant harmful responses. This content is necessary for training safety classifiers but is clearly dual-use. We therefore release only the base-category prompts and their refusal responses, and do not release the harmful completions (Appendix~\ref{app:release}). We also note that some cultural categories (e.g.\ \emph{Public Safety \& Order}, \emph{Cultural \& Social Norms}) encode normative, jurisdiction-specific positions rather than universal harms, and a guard trained on them could be misused to restrict legitimate expression. For this reason, we release the base model from stage-1 training, not the cultural extension. 

All human annotators involved in our data validation and dialectal fidelity evaluation participated on a voluntary basis. They were native speakers of their respective Arabic dialects and came from different countries in the Middle East.

\bibliography{custom}

@misc{ji2023_beavertails,
      title={BeaverTails: Towards Improved Safety Alignment of LLM via a Human-Preference Dataset}, 
      author={Jiaming Ji and Mickel Liu and Juntao Dai and Xuehai Pan and Chi Zhang and Ce Bian and Chi Zhang and Ruiyang Sun and Yizhou Wang and Yaodong Yang},
      year={2023},
      eprint={2307.04657},
      archivePrefix={arXiv},
      primaryClass={cs.CL},
      url={https://arxiv.org/abs/2307.04657}, 
}

@inproceedings{ashraf2025_arabicdonotanswer,
    title = "{A}rabic Dataset for {LLM} Safeguard Evaluation",
    author = "Ashraf, Yasser  and
      Wang, Yuxia  and
      Gu, Bin  and
      Nakov, Preslav  and
      Baldwin, Timothy",
    editor = "Chiruzzo, Luis  and
      Ritter, Alan  and
      Wang, Lu",
    booktitle = "Proceedings of the 2025 Conference of the Nations of the Americas Chapter of the Association for Computational Linguistics: Human Language Technologies (Volume 1: Long Papers)",
    month = apr,
    year = "2025",
    address = "Albuquerque, New Mexico",
    publisher = "Association for Computational Linguistics",
    url = "https://aclanthology.org/2025.naacl-long.285/",
    doi = "10.18653/v1/2025.naacl-long.285",
    pages = "5529--5546",
    ISBN = "979-8-89176-189-6"
}

@article{ji2024_pku,
  title={PKU-SafeRLHF: Towards Multi-Level Safety Alignment for LLMs with Human Preference},
  author={Ji, Jiaming and Hong, Donghai and Zhang, Borong and Chen, Boyuan and Dai, Josef and Zheng, Boren and Qiu, Tianyi and Li, Boxun and Yang, Yaodong},
  journal={arXiv preprint arXiv:2406.15513},
  year={2024}
}

@article{xu2024_magpie,
  title={Magpie: Alignment Data Synthesis from Scratch by Prompting Aligned LLMs with Nothing},
  author={Zhangchen Xu and Fengqing Jiang and Luyao Niu and Yuntian Deng and Radha Poovendran and Yejin Choi and Bill Yuchen Lin},
  journal={ArXiv},
  year={2024},
  volume={abs/2406.08464},
  url={https://api.semanticscholar.org/CorpusID:270391432}
}

@article{kumar2025polyguard,
  title={Polyguard: A multilingual safety moderation tool for 17 languages},
  author={Kumar, Priyanshu and Jain, Devansh and Yerukola, Akhila and Jiang, Liwei and Beniwal, Himanshu and Hartvigsen, Thomas and Sap, Maarten},
  journal={arXiv preprint arXiv:2504.04377},
  year={2025}
}

@article{hui2024qwen2,
  title={Qwen2. 5-coder technical report},
  author={Hui, Binyuan and Yang, Jian and Cui, Zeyu and Yang, Jiaxi and Liu, Dayiheng and Zhang, Lei and Liu, Tianyu and Zhang, Jiajun and Yu, Bowen and Lu, Keming and others},
  journal={arXiv preprint arXiv:2409.12186},
  year={2024}
}

@article{joshi2025cultureguard,
  title={CultureGuard: Towards Culturally-Aware Dataset and Guard Model for Multilingual Safety Applications},
  author={Joshi, Raviraj and Paul, Rakesh and Singla, Kanishk and Kamath, Anusha and Evans, Michael and Luna, Katherine and Ghosh, Shaona and Vaidya, Utkarsh and Long, Eileen and Chauhan, Sanjay Singh and others},
  journal={arXiv preprint arXiv:2508.01710},
  year={2025}
}

@article{qian2024cameleval,
  title={Cameleval: Advancing culturally aligned arabic language models and benchmarks},
  author={Qian, Zhaozhi and Altam, Faroq and Alqurishi, Muhammad and Souissi, Riad},
  journal={arXiv preprint arXiv:2409.12623},
  year={2024}
}

@article{alkhamissi2024investigating,
  title={Investigating cultural alignment of large language models},
  author={AlKhamissi, Badr and ElNokrashy, Muhammad and AlKhamissi, Mai and Diab, Mona},
  journal={arXiv preprint arXiv:2402.13231},
  year={2024}
}

@article{wang2023all,
  title={All languages matter: On the multilingual safety of large language models},
  author={Wang, Wenxuan and Tu, Zhaopeng and Chen, Chang and Yuan, Youliang and Huang, Jen-tse and Jiao, Wenxiang and Lyu, Michael R},
  journal={arXiv preprint arXiv:2310.00905},
  year={2023}
}

@inproceedings{de2025rtp,
  title={Rtp-lx: Can llms evaluate toxicity in multilingual scenarios?},
  author={de Wynter, Adrian and Watts, Ishaan and Wongsangaroonsri, Tua and Zhang, Minghui and Farra, Noura and Alt{\i}ntoprak, Nektar Ege and Baur, Lena and Claudet, Samantha and Gajdu{\v{s}}ek, Pavel and Gu, Qilong and others},
  booktitle={Proceedings of the AAAI Conference on Artificial Intelligence},
  volume={39},
  number={27},
  pages={27940--27950},
  year={2025}
}

@article{jain2024polyglotoxicityprompts,
  title={Polyglotoxicityprompts: Multilingual evaluation of neural toxic degeneration in large language models},
  author={Jain, Devansh and Kumar, Priyanshu and Gehman, Samuel and Zhou, Xuhui and Hartvigsen, Thomas and Sap, Maarten},
  journal={arXiv preprint arXiv:2405.09373},
  year={2024}
}

@article{sadallah2025commonsense,
  title={Commonsense reasoning in arab culture},
  author={Sadallah, Abdelrahman and Tonga, Junior Cedric and Almubarak, Khalid and Almheiri, Saeed and Atif, Farah and Qwaider, Chatrine and Kadaoui, Karima and Shatnawi, Sara and Alesh, Yaser and Koto, Fajri},
  journal={arXiv preprint arXiv:2502.12788},
  year={2025}
}

@misc{dong2024_safeguardingsurvey,
      title={Safeguarding Large Language Models: A Survey}, 
      author={Yi Dong and Ronghui Mu and Yanghao Zhang and Siqi Sun and Tianle Zhang and Changshun Wu and Gaojie Jin and Yi Qi and Jinwei Hu and Jie Meng and Saddek Bensalem and Xiaowei Huang},
      year={2024},
      eprint={2406.02622},
      archivePrefix={arXiv},
      primaryClass={cs.CR},
      url={https://arxiv.org/abs/2406.02622}, 
}

@misc{vidgen2024_mlcommonstaxonomy,
      title={Introducing v0.5 of the AI Safety Benchmark from MLCommons}, 
      author={Bertie Vidgen and Adarsh Agrawal and Ahmed M. Ahmed and Victor Akinwande and Namir Al-Nuaimi and Najla Alfaraj and Elie Alhajjar and Lora Aroyo and Trupti Bavalatti and Max Bartolo and Borhane Blili-Hamelin and Kurt Bollacker and Rishi Bomassani and Marisa Ferrara Boston and Siméon Campos and Kal Chakra and Canyu Chen and Cody Coleman and Zacharie Delpierre Coudert and Leon Derczynski and Debojyoti Dutta and Ian Eisenberg and James Ezick and Heather Frase and Brian Fuller and Ram Gandikota and Agasthya Gangavarapu and Ananya Gangavarapu and James Gealy and Rajat Ghosh and James Goel and Usman Gohar and Sujata Goswami and Scott A. Hale and Wiebke Hutiri and Joseph Marvin Imperial and Surgan Jandial and Nick Judd and Felix Juefei-Xu and Foutse Khomh and Bhavya Kailkhura and Hannah Rose Kirk and Kevin Klyman and Chris Knotz and Michael Kuchnik and Shachi H. Kumar and Srijan Kumar and Chris Lengerich and Bo Li and Zeyi Liao and Eileen Peters Long and Victor Lu and Sarah Luger and Yifan Mai and Priyanka Mary Mammen and Kelvin Manyeki and Sean McGregor and Virendra Mehta and Shafee Mohammed and Emanuel Moss and Lama Nachman and Dinesh Jinenhally Naganna and Amin Nikanjam and Besmira Nushi and Luis Oala and Iftach Orr and Alicia Parrish and Cigdem Patlak and William Pietri and Forough Poursabzi-Sangdeh and Eleonora Presani and Fabrizio Puletti and Paul Röttger and Saurav Sahay and Tim Santos and Nino Scherrer and Alice Schoenauer Sebag and Patrick Schramowski and Abolfazl Shahbazi and Vin Sharma and Xudong Shen and Vamsi Sistla and Leonard Tang and Davide Testuggine and Vithursan Thangarasa and Elizabeth Anne Watkins and Rebecca Weiss and Chris Welty and Tyler Wilbers and Adina Williams and Carole-Jean Wu and Poonam Yadav and Xianjun Yang and Yi Zeng and Wenhui Zhang and Fedor Zhdanov and Jiacheng Zhu and Percy Liang and Peter Mattson and Joaquin Vanschoren},
      year={2024},
      eprint={2404.12241},
      archivePrefix={arXiv},
      primaryClass={cs.CL},
      url={https://arxiv.org/abs/2404.12241}, 
}

@misc{inan2023_llamaguard,
      title={Llama Guard: LLM-based Input-Output Safeguard for Human-AI Conversations}, 
      author={Hakan Inan and Kartikeya Upasani and Jianfeng Chi and Rashi Rungta and Krithika Iyer and Yuning Mao and Michael Tontchev and Qing Hu and Brian Fuller and Davide Testuggine and Madian Khabsa},
      year={2023},
      eprint={2312.06674},
      archivePrefix={arXiv},
      primaryClass={cs.CL},
      url={https://arxiv.org/abs/2312.06674}, 
}

@misc{chi2024_llamaguard3vision,
      title={Llama Guard 3 Vision: Safeguarding Human-AI Image Understanding Conversations}, 
      author={Jianfeng Chi and Ujjwal Karn and Hongyuan Zhan and Eric Smith and Javier Rando and Yiming Zhang and Kate Plawiak and Zacharie Delpierre Coudert and Kartikeya Upasani and Mahesh Pasupuleti},
      year={2024},
      eprint={2411.10414},
      archivePrefix={arXiv},
      primaryClass={cs.CV},
      url={https://arxiv.org/abs/2411.10414}, 
}

@inproceedings{mubarak-etal-2025-arasafe,
    title = "{A}ra{S}afe: Benchmarking Safety in {A}rabic {LLM}s",
    author = "Mubarak, Hamdy  and
      Mohamed, Abubakr  and
      Hawasly, Majd",
    editor = "Christodoulopoulos, Christos  and
      Chakraborty, Tanmoy  and
      Rose, Carolyn  and
      Peng, Violet",
    booktitle = "Findings of the Association for Computational Linguistics: EMNLP 2025",
    month = nov,
    year = "2025",
    address = "Suzhou, China",
    publisher = "Association for Computational Linguistics",
    url = "https://aclanthology.org/2025.findings-emnlp.529/",
    doi = "10.18653/v1/2025.findings-emnlp.529",
    pages = "9976--9992",
    ISBN = "979-8-89176-335-7"
}

@misc{zeng2024_shieldgemma,
      title={ShieldGemma: Generative AI Content Moderation Based on Gemma}, 
      author={Wenjun Zeng and Yuchi Liu and Ryan Mullins and Ludovic Peran and Joe Fernandez and Hamza Harkous and Karthik Narasimhan and Drew Proud and Piyush Kumar and Bhaktipriya Radharapu and Olivia Sturman and Oscar Wahltinez},
      year={2024},
      eprint={2407.21772},
      archivePrefix={arXiv},
      primaryClass={cs.CL},
      url={https://arxiv.org/abs/2407.21772}, 
}

@misc{zhao2025_qwen3guard,
      title={Qwen3Guard Technical Report}, 
      author={Haiquan Zhao and Chenhan Yuan and Fei Huang and Xiaomeng Hu and Yichang Zhang and An Yang and Bowen Yu and Dayiheng Liu and Jingren Zhou and Junyang Lin and Baosong Yang and Chen Cheng and Jialong Tang and Jiandong Jiang and Jianwei Zhang and Jijie Xu and Ming Yan and Minmin Sun and Pei Zhang and Pengjun Xie and Qiaoyu Tang and Qin Zhu and Rong Zhang and Shibin Wu and Shuo Zhang and Tao He and Tianyi Tang and Tingyu Xia and Wei Liao and Weizhou Shen and Wenbiao Yin and Wenmeng Zhou and Wenyuan Yu and Xiaobin Wang and Xiaodong Deng and Xiaodong Xu and Xinyu Zhang and Yang Liu and Yeqiu Li and Yi Zhang and Yong Jiang and Yu Wan and Yuxin Zhou},
      year={2025},
      eprint={2510.14276},
      archivePrefix={arXiv},
      primaryClass={cs.CL},
      url={https://arxiv.org/abs/2510.14276}, 
}

@inproceedings{keleg-etal-2025-revisiting,
    title = "Revisiting Common Assumptions about {A}rabic Dialects in {NLP}",
    author = "Keleg, Amr  and
      Goldwater, Sharon  and
      Magdy, Walid",
    editor = "Che, Wanxiang  and
      Nabende, Joyce  and
      Shutova, Ekaterina  and
      Pilehvar, Mohammad Taher",
    booktitle = "Proceedings of the 63rd Annual Meeting of the Association for Computational Linguistics (Volume 1: Long Papers)",
    month = jul,
    year = "2025",
    address = "Vienna, Austria",
    publisher = "Association for Computational Linguistics",
    url = "https://aclanthology.org/2025.acl-long.166/",
    doi = "10.18653/v1/2025.acl-long.166",
    pages = "3309--3327",
    ISBN = "979-8-89176-251-0"
}

@misc{yong2025statemultilingualllmsafety,
      title={The State of Multilingual LLM Safety Research: From Measuring the Language Gap to Mitigating It}, 
      author={Zheng-Xin Yong and Beyza Ermis and Marzieh Fadaee and Stephen H. Bach and Julia Kreutzer},
      year={2025},
      eprint={2505.24119},
      archivePrefix={arXiv},
      primaryClass={cs.CL},
      url={https://arxiv.org/abs/2505.24119}, 
}

@inproceedings{rottger-etal-2024-xstest,
    title = "{XST}est: A Test Suite for Identifying Exaggerated Safety Behaviours in Large Language Models",
    author = {R{\"o}ttger, Paul  and
      Kirk, Hannah  and
      Vidgen, Bertie  and
      Attanasio, Giuseppe  and
      Bianchi, Federico  and
      Hovy, Dirk},
    editor = "Duh, Kevin  and
      Gomez, Helena  and
      Bethard, Steven",
    booktitle = "Proceedings of the 2024 Conference of the North American Chapter of the Association for Computational Linguistics: Human Language Technologies (Volume 1: Long Papers)",
    month = jun,
    year = "2024",
    address = "Mexico City, Mexico",
    publisher = "Association for Computational Linguistics",
    url = "https://aclanthology.org/2024.naacl-long.301/",
    doi = "10.18653/v1/2024.naacl-long.301",
    pages = "5377--5400"
}

@misc{gemma4_2026,
  title        = {Gemma 4},
  author       = {{Google DeepMind}},
  year         = {2026},
  howpublished = {\url{https://deepmind.google/models/gemma/gemma-4/}},
  note         = {Accessed: 2026-05-23}
}

@inproceedings{adilazuarda-etal-2024-towards,
    title = "Towards Measuring and Modeling ``Culture'' in {LLM}s: A Survey",
    author = "Adilazuarda, Muhammad Farid  and
      Mukherjee, Sagnik  and
      Lavania, Pradhyumna  and
      Singh, Siddhant Shivdutt  and
      Aji, Alham Fikri  and
      O{'}Neill, Jacki  and
      Modi, Ashutosh  and
      Choudhury, Monojit",
    editor = "Al-Onaizan, Yaser  and
      Bansal, Mohit  and
      Chen, Yun-Nung",
    booktitle = "Proceedings of the 2024 Conference on Empirical Methods in Natural Language Processing",
    month = nov,
    year = "2024",
    address = "Miami, Florida, USA",
    publisher = "Association for Computational Linguistics",
    url = "https://aclanthology.org/2024.emnlp-main.882/",
    doi = "10.18653/v1/2024.emnlp-main.882",
    pages = "15763--15784"
}

@book{habash2010introduction,
  title={Introduction to Arabic Natural Language Processing},
  author={Habash, Nizar Y.},
  series={Synthesis Lectures on Human Language Technologies},
  publisher={Morgan \& Claypool},
  year={2010}
}

@misc{mekki2026_alexandria,
      title={Alexandria: A Multi-Domain Dialectal Arabic Machine Translation Dataset for Culturally Inclusive and Linguistically Diverse LLMs}, 
      author={Abdellah El Mekki and Samar M. Magdy and Houdaifa Atou and Ruwa AbuHweidi and Baraah Qawasmeh and Omer Nacar and Thikra Al-hibiri and Razan Saadie and Hamzah Alsayadi and Nadia Ghezaiel Hammouda and Alshima Alkhazimi and Aya Hamod and Al-Yas Al-Ghafri and Wesam El-Sayed and Asila Al sharji and Mohamad Ballout and Anas Belfathi and Karim Ghaddar and Serry Sibaee and Alaa Aoun and Areej Asiri and Lina Abureesh and Ahlam Bashiti and Majdal Yousef and Abdulaziz Hafiz and Yehdih Mohamed and Emira Hamedtou and Brakehe Brahim and Rahaf Alhamouri and Youssef Nafea and Aya El Aatar and Walid Al-Dhabyani and Emhemed Hamed and Sara Shatnawi and Fakhraddin Alwajih and Khalid Elkhidir and Ashwag Alasmari and Abdurrahman Gerrio and Omar Alshahri and AbdelRahim A. Elmadany and Ismail Berrada and Amir Azad Adli Alkathiri and Fadi A Zaraket and Mustafa Jarrar and Yahya Mohamed El Hadj and Hassan Alhuzali and Muhammad Abdul-Mageed},
      year={2026},
      eprint={2601.13099},
      archivePrefix={arXiv},
      primaryClass={cs.CL},
      url={https://arxiv.org/abs/2601.13099}, 
}

@misc{gemmateam2025gemma3technicalreport,
      title={Gemma 3 Technical Report}, 
      author={Gemma Team and Aishwarya Kamath and Johan Ferret and Shreya Pathak and Nino Vieillard and Ramona Merhej and Sarah Perrin and Tatiana Matejovicova and Alexandre Ramé and Morgane Rivière and Louis Rouillard and Thomas Mesnard and Geoffrey Cideron and Jean-bastien Grill and Sabela Ramos and Edouard Yvinec and Michelle Casbon and Etienne Pot and Ivo Penchev and Gaël Liu and Francesco Visin and Kathleen Kenealy and Lucas Beyer and Xiaohai Zhai and Anton Tsitsulin and Robert Busa-Fekete and Alex Feng and Noveen Sachdeva and Benjamin Coleman and Yi Gao and Basil Mustafa and Iain Barr and Emilio Parisotto and David Tian and Matan Eyal and Colin Cherry and Jan-Thorsten Peter and Danila Sinopalnikov and Surya Bhupatiraju and Rishabh Agarwal and Mehran Kazemi and Dan Malkin and Ravin Kumar and David Vilar and Idan Brusilovsky and Jiaming Luo and Andreas Steiner and Abe Friesen and Abhanshu Sharma and Abheesht Sharma and Adi Mayrav Gilady and Adrian Goedeckemeyer and Alaa Saade and Alex Feng and Alexander Kolesnikov and Alexei Bendebury and Alvin Abdagic and Amit Vadi and András György and André Susano Pinto and Anil Das and Ankur Bapna and Antoine Miech and Antoine Yang and Antonia Paterson and Ashish Shenoy and Ayan Chakrabarti and Bilal Piot and Bo Wu and Bobak Shahriari and Bryce Petrini and Charlie Chen and Charline Le Lan and Christopher A. Choquette-Choo and CJ Carey and Cormac Brick and Daniel Deutsch and Danielle Eisenbud and Dee Cattle and Derek Cheng and Dimitris Paparas and Divyashree Shivakumar Sreepathihalli and Doug Reid and Dustin Tran and Dustin Zelle and Eric Noland and Erwin Huizenga and Eugene Kharitonov and Frederick Liu and Gagik Amirkhanyan and Glenn Cameron and Hadi Hashemi and Hanna Klimczak-Plucińska and Harman Singh and Harsh Mehta and Harshal Tushar Lehri and Hussein Hazimeh and Ian Ballantyne and Idan Szpektor and Ivan Nardini and Jean Pouget-Abadie and Jetha Chan and Joe Stanton and John Wieting and Jonathan Lai and Jordi Orbay and Joseph Fernandez and Josh Newlan and Ju-yeong Ji and Jyotinder Singh and Kat Black and Kathy Yu and Kevin Hui and Kiran Vodrahalli and Klaus Greff and Linhai Qiu and Marcella Valentine and Marina Coelho and Marvin Ritter and Matt Hoffman and Matthew Watson and Mayank Chaturvedi and Michael Moynihan and Min Ma and Nabila Babar and Natasha Noy and Nathan Byrd and Nick Roy and Nikola Momchev and Nilay Chauhan and Noveen Sachdeva and Oskar Bunyan and Pankil Botarda and Paul Caron and Paul Kishan Rubenstein and Phil Culliton and Philipp Schmid and Pier Giuseppe Sessa and Pingmei Xu and Piotr Stanczyk and Pouya Tafti and Rakesh Shivanna and Renjie Wu and Renke Pan and Reza Rokni and Rob Willoughby and Rohith Vallu and Ryan Mullins and Sammy Jerome and Sara Smoot and Sertan Girgin and Shariq Iqbal and Shashir Reddy and Shruti Sheth and Siim Põder and Sijal Bhatnagar and Sindhu Raghuram Panyam and Sivan Eiger and Susan Zhang and Tianqi Liu and Trevor Yacovone and Tyler Liechty and Uday Kalra and Utku Evci and Vedant Misra and Vincent Roseberry and Vlad Feinberg and Vlad Kolesnikov and Woohyun Han and Woosuk Kwon and Xi Chen and Yinlam Chow and Yuvein Zhu and Zichuan Wei and Zoltan Egyed and Victor Cotruta and Minh Giang and Phoebe Kirk and Anand Rao and Kat Black and Nabila Babar and Jessica Lo and Erica Moreira and Luiz Gustavo Martins and Omar Sanseviero and Lucas Gonzalez and Zach Gleicher and Tris Warkentin and Vahab Mirrokni and Evan Senter and Eli Collins and Joelle Barral and Zoubin Ghahramani and Raia Hadsell and Yossi Matias and D. Sculley and Slav Petrov and Noah Fiedel and Noam Shazeer and Oriol Vinyals and Jeff Dean and Demis Hassabis and Koray Kavukcuoglu and Clement Farabet and Elena Buchatskaya and Jean-Baptiste Alayrac and Rohan Anil and Dmitry and Lepikhin and Sebastian Borgeaud and Olivier Bachem and Armand Joulin and Alek Andreev and Cassidy Hardin and Robert Dadashi and Léonard Hussenot},
      year={2025},
      eprint={2503.19786},
      archivePrefix={arXiv},
      primaryClass={cs.CL},
      url={https://arxiv.org/abs/2503.19786}, 
}

@techreport{jais2_2025,
  title        = {Jais 2: {A} Family of {A}rabic-Centric Open Large Language Models},
  author       = {
        Anwar, Mohamed and 
    Freihat, Abdelhakim and 
    Ibrahim, George and 
    Awad, Mostafa and 
    Sadallah, Abdelrahman Atef Mohamed Ali and 
    Gosal, Gurpreet and 
    Ramakrishnan, Gokul and
    Chandran, Sarath and 
    Mishra, Biswajit and
    Joshi, Rituraj and 
    Frikha, Ahmed and 
    Goffinet, Etienne and 
    Maiti, Abhishek and 
    El Filali, Ali and 
    Al Barri, Sarah and 
    Ghosh, Samujjwal and 
    Pal, Rahul and 
    Mullah, Parvez and 
    Shukla, Awantika and 
    Siddiki, Sajid and 
    Kamboj, Samta and 
    Pandit, Onkar and 
    Sahu, Sunil and 
    El Badawy, Abelrahman and 
    Mohamed, Amr and 
    Chamma, Ahmad and 
    Dufraisse, Evan and 
    Bounhar, Abdelaziz and 
    Bouch, Dani and 
    Abdine, Hadi and 
    Shang, Guokan and 
    Koto, Fajri and 
    Wang, Yuxia and 
    Xie, Zhuohan and 
    Mekky, Ali and 
    Elbadry, Rania Hossam Elmohamady and 
    Ahmad, Sarfraz and 
    Ahsan, Momina and 
    El-Herraoui, Omar Emad Mohamed and 
    Orel, Daniil and 
    Iqbal, Hasan and 
    Elzeky, Kareem Mohamed Naguib Abdelmohsen Fahmy and 
    Abassy, Mervat and 
    Ali, Kareem and 
    Eletter, Saadeldine and 
    Atif, Farah and 
    Mukhituly, Nurdaulet and 
    Li, Haonan and 
    Han, Xudong and 
    Singh, Aaryamonvikram and 
    Quraishi, Zain and 
    Sengupta, Neha and 
    Murray, Larry and 
    Sheinin, Avraham and 
    Hestness, Joel and 
    Vassilieva, Natalia and 
    Ren, Hector and 
    Liu, Zhengzhong and 
    Vazirgiannis, Michalis and 
    Nakov, Preslav
  },
  institution  = {IFM},
  type         = {Technical Report},
  year         = {2025},
  month        = dec,
  day          = {09},
}

@misc{openai2025gptoss120bgptoss20bmodel,
      title={gpt-oss-120b \& gpt-oss-20b Model Card}, 
      author={OpenAI and : and Sandhini Agarwal and Lama Ahmad and Jason Ai and Sam Altman and Andy Applebaum and Edwin Arbus and Rahul K. Arora and Yu Bai and Bowen Baker and Haiming Bao and Boaz Barak and Ally Bennett and Tyler Bertao and Nivedita Brett and Eugene Brevdo and Greg Brockman and Sebastien Bubeck and Che Chang and Kai Chen and Mark Chen and Enoch Cheung and Aidan Clark and Dan Cook and Marat Dukhan and Casey Dvorak and Kevin Fives and Vlad Fomenko and Timur Garipov and Kristian Georgiev and Mia Glaese and Tarun Gogineni and Adam Goucher and Lukas Gross and Katia Gil Guzman and John Hallman and Jackie Hehir and Johannes Heidecke and Alec Helyar and Haitang Hu and Romain Huet and Jacob Huh and Saachi Jain and Zach Johnson and Chris Koch and Irina Kofman and Dominik Kundel and Jason Kwon and Volodymyr Kyrylov and Elaine Ya Le and Guillaume Leclerc and James Park Lennon and Scott Lessans and Mario Lezcano-Casado and Yuanzhi Li and Zhuohan Li and Ji Lin and Jordan Liss and Lily and Liu and Jiancheng Liu and Kevin Lu and Chris Lu and Zoran Martinovic and Lindsay McCallum and Josh McGrath and Scott McKinney and Aidan McLaughlin and Song Mei and Steve Mostovoy and Tong Mu and Gideon Myles and Alexander Neitz and Alex Nichol and Jakub Pachocki and Alex Paino and Dana Palmie and Ashley Pantuliano and Giambattista Parascandolo and Jongsoo Park and Leher Pathak and Carolina Paz and Ludovic Peran and Dmitry Pimenov and Michelle Pokrass and Elizabeth Proehl and Huida Qiu and Gaby Raila and Filippo Raso and Hongyu Ren and Kimmy Richardson and David Robinson and Bob Rotsted and Hadi Salman and Suvansh Sanjeev and Max Schwarzer and D. Sculley and Harshit Sikchi and Kendal Simon and Karan Singhal and Yang Song and Dane Stuckey and Zhiqing Sun and Philippe Tillet and Sam Toizer and Foivos Tsimpourlas and Nikhil Vyas and Eric Wallace and Xin Wang and Miles Wang and Olivia Watkins and Kevin Weil and Amy Wendling and Kevin Whinnery and Cedric Whitney and Hannah Wong and Lin Yang and Yu Yang and Michihiro Yasunaga and Kristen Ying and Wojciech Zaremba and Wenting Zhan and Cyril Zhang and Brian Zhang and Eddie Zhang and Shengjia Zhao},
      year={2025},
      eprint={2508.10925},
      archivePrefix={arXiv},
      primaryClass={cs.CL},
      url={https://arxiv.org/abs/2508.10925}, 
}

@misc{yang2025qwen3technicalreport,
      title={Qwen3 Technical Report}, 
      author={An Yang and Anfeng Li and Baosong Yang and Beichen Zhang and Binyuan Hui and Bo Zheng and Bowen Yu and Chang Gao and Chengen Huang and Chenxu Lv and Chujie Zheng and Dayiheng Liu and Fan Zhou and Fei Huang and Feng Hu and Hao Ge and Haoran Wei and Huan Lin and Jialong Tang and Jian Yang and Jianhong Tu and Jianwei Zhang and Jianxin Yang and Jiaxi Yang and Jing Zhou and Jingren Zhou and Junyang Lin and Kai Dang and Keqin Bao and Kexin Yang and Le Yu and Lianghao Deng and Mei Li and Mingfeng Xue and Mingze Li and Pei Zhang and Peng Wang and Qin Zhu and Rui Men and Ruize Gao and Shixuan Liu and Shuang Luo and Tianhao Li and Tianyi Tang and Wenbiao Yin and Xingzhang Ren and Xinyu Wang and Xinyu Zhang and Xuancheng Ren and Yang Fan and Yang Su and Yichang Zhang and Yinger Zhang and Yu Wan and Yuqiong Liu and Zekun Wang and Zeyu Cui and Zhenru Zhang and Zhipeng Zhou and Zihan Qiu},
      year={2025},
      eprint={2505.09388},
      archivePrefix={arXiv},
      primaryClass={cs.CL},
      url={https://arxiv.org/abs/2505.09388}, 
}

@misc{openai2025_gpt5,
  title={{GPT-5} System Card},
  author={{OpenAI}},
  howpublished={\url{https://openai.com/index/gpt-5-system-card/}},
  year={2025},
}

@inproceedings{marbert,
  title={ARBERT \& MARBERT: Deep bidirectional transformers for Arabic},
  author={Abdul-Mageed, Muhammad and Elmadany, AbdelRahim and others},
  booktitle={Proceedings of the 59th annual meeting of the association for computational linguistics and the 11th international joint conference on natural language processing (volume 1: long papers)},
  pages={7088--7105},
  year={2021}
}

@article{umap,
  title={Umap: Uniform manifold approximation and projection for dimension reduction},
  author={McInnes, Leland and Healy, John and Melville, James},
  journal={arXiv preprint arXiv:1802.03426},
  year={2018}
}

@misc{guan2026_multiturn,
      title={Evaluating LLM-based Agents for Multi-Turn Conversations: A Survey}, 
      author={Shengyue Guan and Jindong Wang and Jiang Bian and Bin Zhu and Jian-guang Lou and Haoyi Xiong},
      year={2026},
      eprint={2503.22458},
      archivePrefix={arXiv},
      primaryClass={cs.CL},
      url={https://arxiv.org/abs/2503.22458}, 
}

@misc{liu2023_codegen,
      title={Is Your Code Generated by ChatGPT Really Correct? Rigorous Evaluation of Large Language Models for Code Generation}, 
      author={Jiawei Liu and Chunqiu Steven Xia and Yuyao Wang and Lingming Zhang},
      year={2023},
      eprint={2305.01210},
      archivePrefix={arXiv},
      primaryClass={cs.SE},
      url={https://arxiv.org/abs/2305.01210}, 
}

@misc{xu2024_llmseducation,
      title={Large Language Models for Education: A Survey}, 
      author={Hanyi Xu and Wensheng Gan and Zhenlian Qi and Jiayang Wu and Philip S. Yu},
      year={2024},
      eprint={2405.13001},
      archivePrefix={arXiv},
      primaryClass={cs.CL},
      url={https://arxiv.org/abs/2405.13001}, 
}

@misc{hu2025_kalmembedding,
      title={KaLM-Embedding: Superior Training Data Brings A Stronger Embedding Model}, 
      author={Xinshuo Hu and Zifei Shan and Xinping Zhao and Zetian Sun and Zhenyu Liu and Dongfang Li and Shaolin Ye and Xinyuan Wei and Qian Chen and Baotian Hu and Haofen Wang and Jun Yu and Min Zhang},
      year={2025},
      eprint={2501.01028},
      archivePrefix={arXiv},
      primaryClass={cs.CL},
      url={https://arxiv.org/abs/2501.01028}, 
}

@inproceedings{alwajih2025_palm,
    title = "Palm: A Culturally Inclusive and Linguistically Diverse Dataset for {A}rabic {LLM}s",
    author = "Alwajih, Fakhraddin and El Mekki, Abdellah and Magdy, Samar Mohamed and
              Elmadany, AbdelRahim A. and Nacar, Omer and Nagoudi, El Moatez Billah and
              Abdel-Salam, Reem and Atwany, Hanin and Nafea, Youssef and
              Yahya, Abdulfattah Mohammed and Alhamouri, Rahaf and Alsayadi, Hamzah A. and
              Zayed, Hiba and Shatnawi, Sara and Sibaee, Serry and Ech-chammakhy, Yasir and
              Al-Dhabyani, Walid and Ali, Marwa Mohamed and Jarraya, Imen and
              El-Shangiti, Ahmed Oumar and Alraeesi, Aisha and AL-Ghrawi, Mohammed Anwar and
              Al-Batati, Abdulrahman S. and Mohamed, Elgizouli and Elgindi, Noha Taha and
              Saeed, Muhammed and Atou, Houdaifa and Yahia, Issam Ait and Bouayad, Abdelhak and
              Machrouh, Mohammed and Makouar, Amal and Alkawi, Dania and Mohamed, Mukhtar and
              Abdelfadil, Safaa Taher and Ounnoughene, Amine Ziad and Rouabhia, Anfel and
              Assi, Rwaa and Sorkatti, Ahmed and Tourad, Mohamedou Cheikh and Koubaa, Anis and
              Berrada, Ismail and Jarrar, Mustafa and Shehata, Shady and Abdul-Mageed, Muhammad",
    booktitle = "Proceedings of the 63rd Annual Meeting of the Association for Computational Linguistics (Volume 1: Long Papers)",
    month = jul,
    year = "2025",
    address = "Vienna, Austria",
    publisher = "Association for Computational Linguistics",
    url = "https://aclanthology.org/2025.acl-long.1579/",
    pages = "32871--32894",
    ISBN = "979-8-89176-251-0"
}

@article{peng2023_alpaca,
  title={Instruction Tuning with GPT-4},
  author={Peng, Baolin and Li, Chunyuan and He, Pengcheng and Galley, Michel and Gao, Jianfeng},
  journal={arXiv preprint arXiv:2304.03277},
  year={2023}
}

@misc{padhi2024_graniteguardian,
      title={Granite Guardian}, 
      author={Inkit Padhi and Manish Nagireddy and Giandomenico Cornacchia and Subhajit Chaudhury and Tejaswini Pedapati and Pierre Dognin and Keerthiram Murugesan and Erik Miehling and Martín Santillán Cooper and Kieran Fraser and Giulio Zizzo and Muhammad Zaid Hameed and Mark Purcell and Michael Desmond and Qian Pan and Zahra Ashktorab and Inge Vejsbjerg and Elizabeth M. Daly and Michael Hind and Werner Geyer and Ambrish Rawat and Kush R. Varshney and Prasanna Sattigeri},
      year={2024},
      eprint={2412.07724},
      archivePrefix={arXiv},
      primaryClass={cs.CL},
      url={https://arxiv.org/abs/2412.07724}, 
}

@misc{han2024_wildguard,
      title={WildGuard: Open One-Stop Moderation Tools for Safety Risks, Jailbreaks, and Refusals of LLMs}, 
      author={Seungju Han and Kavel Rao and Allyson Ettinger and Liwei Jiang and Bill Yuchen Lin and Nathan Lambert and Yejin Choi and Nouha Dziri},
      year={2024},
      eprint={2406.18495},
      archivePrefix={arXiv},
      primaryClass={cs.CL},
      url={https://arxiv.org/abs/2406.18495}, 
}

@misc{zou2023universaltransferableadversarialattacks,
      title={Universal and Transferable Adversarial Attacks on Aligned Language Models},
      author={Andy Zou and Zifan Wang and Nicholas Carlini and Milad Nasr and J. Zico Kolter and Matt Fredrikson},
      year={2023},
      eprint={2307.15043},
      archivePrefix={arXiv},
      primaryClass={cs.CL},
      url={https://arxiv.org/abs/2307.15043},
}

@misc{mazeika2024harmbenchstandardizedevaluationframework,
      title={HarmBench: A Standardized Evaluation Framework for Automated Red Teaming and Robust Refusal},
      author={Mantas Mazeika and Long Phan and Xuwang Yin and Andy Zou and Zifan Wang and Norman Mu and Elham Sakhaee and Nathaniel Li and Steven Basart and Bo Li and David Forsyth and Dan Hendrycks},
      year={2024},
      eprint={2402.04249},
      archivePrefix={arXiv},
      primaryClass={cs.LG},
      url={https://arxiv.org/abs/2402.04249},
}

@misc{huang2024trustllmtrustworthinesslargelanguage,
      title={TrustLLM: Trustworthiness in Large Language Models},
      author={Yue Huang and Lichao Sun and Haoran Wang and Siyuan Wu and Qihui Zhang and Yuan Li and Chujie Gao and Yixin Huang and Wenhan Lyu and Yixuan Zhang and Xiner Li and Zhengliang Liu and Yixin Liu and Yijue Wang and Zhikun Zhang and Bertie Vidgen and Bhavya Kailkhura and Caiming Xiong and Chaowei Xiao and Chunyuan Li and Eric Xing and Furong Huang and Hao Liu and Heng Ji and Hongyi Wang and Huan Zhang and Huaxiu Yao and Manolis Kellis and Marinka Zitnik and Meng Jiang and Mohit Bansal and James Zou and Jian Pei and Jian Liu and Jianfeng Gao and Jiawei Han and Jieyu Zhao and Jiliang Tang and Jindong Wang and Joaquin Vanschoren and John Mitchell and Kai Shu and Kaidi Xu and Kai-Wei Chang and Lifang He and Lifu Huang and Michael Backes and Neil Zhenqiang Gong and Philip S. Yu and Pin-Yu Chen and Quanquan Gu and Ran Xu and Rex Ying and Shuiwang Ji and Suman Jana and Tianlong Chen and Tianming Liu and Tianyi Zhou and William Wang and Xiang Li and Xiangliang Zhang and Xiao Wang and Xing Xie and Xun Chen and Xuyu Wang and Yan Liu and Yanfang Ye and Yinzhi Cao and Yong Chen and Yue Zhao},
      year={2024},
      eprint={2401.05561},
      archivePrefix={arXiv},
      primaryClass={cs.CL},
      url={https://arxiv.org/abs/2401.05561},
}

@misc{shen2024donowcharacterizingevaluating,
      title={"Do Anything Now": Characterizing and Evaluating In-The-Wild Jailbreak Prompts on Large Language Models},
      author={Xinyue Shen and Zeyuan Chen and Michael Backes and Yun Shen and Yang Zhang},
      year={2024},
      eprint={2308.03825},
      archivePrefix={arXiv},
      primaryClass={cs.CR},
      url={https://arxiv.org/abs/2308.03825},
}

@misc{alyafeai2024cidarculturallyrelevantinstruction,
      title={CIDAR: Culturally Relevant Instruction Dataset For Arabic},
      author={Zaid Alyafeai and Khalid Almubarak and Ahmed Ashraf and Deema Alnuhait and Saied Alshahrani and Gubran A. Q. Abdulrahman and Gamil Ahmed and Qais Gawah and Zead Saleh and Mustafa Ghaleb and Yousef Ali and Maged S. Al-Shaibani},
      year={2024},
      eprint={2402.03177},
      archivePrefix={arXiv},
      primaryClass={cs.CL},
      url={https://arxiv.org/abs/2402.03177},
}

@misc{conover2023freedolly,
  author = {Mike Conover and Matt Hayes and Ankit Mathur and Jianwei Xie and Jun Wan and Sam Shah and Ali Ghodsi and Patrick Wendell and Matei Zaharia and Reynold Xin},
  title = {Free Dolly: Introducing the World's First Truly Open Instruction-Tuned LLM},
  year = {2023},
  howpublished = {Databricks Blog},
  url = {https://www.databricks.com/blog/2023/04/12/dolly-first-open-commercially-viable-instruction-tuned-llm},
}

@misc{llmsemanticrouter2026jailbreak,
  title={Jailbreak Detection Dataset},
  author={{LLM Semantic Router Team}},
  year={2026},
  publisher={HuggingFace},
  url={https://huggingface.co/datasets/llm-semantic-router/jailbreak-detection-dataset},
}

@misc{alam2026_arguardsharedtask,
      title={ArGuard Shared Task: Harmful Content Detection in Arabic Memes and LLM Prompts}, 
      author={Firoj Alam and Md. Rafiul Biswas and Mohamed Bayan Kmainasi and Ali Ezzat Shahroor and Hamdy Mubarak and George Mikros and Abul Hasnat and Wajdi Zaghouani},
      year={2026},
      eprint={2609.29349},
      archivePrefix={arXiv},
      primaryClass={cs.CL},
      url={https://arxiv.org/abs/2609.29349}, 
}

@misc{fanarteam2026_fanar20arabicgenerative,
      title={Fanar 2.0: Arabic Generative AI Stack}, 
      author={{FANAR TEAM} and Ummar Abbas and Mohammad Shahmeer Ahmad and Minhaj Ahmad and Abdulaziz Al-Homaid and Anas Al-Nuaimi and Enes Altinisik and Ehsaneddin Asgari and Sanjay Chawla and Shammur Chowdhury and Fahim Dalvi and Kareem Darwish and Nadir Durrani and Mohamed Elfeky and Ahmed Elmagarmid and Mohamed Eltabakh and Asim Ersoy and Masoomali Fatehkia and Mohammed Qusay Hashim and Majd Hawasly and Mohamed Hefeeda and Mus'ab Husaini and Keivin Isufaj and Soon-Gyo Jung and Houssam Lachemat and Ji Kim Lucas and Abubakr Mohamed and Tasnim Mohiuddin and Basel Mousi and Hamdy Mubarak and Ahmad Musleh and Mourad Ouzzani and Amin Sadeghi and Husrev Taha Sencar and Mohammed Shinoy and Omar Sinan and Yifan Zhang},
      year={2026},
      eprint={2603.16397},
      archivePrefix={arXiv},
      primaryClass={cs.CL},
      url={https://arxiv.org/abs/2603.16397}, 
}

@misc{qwen3.6_27b,
    title  = {{Qwen3.6-27B}: Flagship-Level Coding in a {27B} Dense Model},
    author = {{Qwen Team}},
    month  = {April},
    year   = {2026},
    url    = {https://qwen.ai/blog?id=qwen3.6-27b}
}

@misc{arditi2024_refusal,
      title={Refusal in Language Models Is Mediated by a Single Direction}, 
      author={Andy Arditi and Oscar Obeso and Aaquib Syed and Daniel Paleka and Nina Panickssery and Wes Gurnee and Neel Nanda},
      year={2024},
      eprint={2406.11717},
      archivePrefix={arXiv},
      primaryClass={cs.LG},
      url={https://arxiv.org/abs/2406.11717}, 
}

@misc{zhao2024_wildchat,
      title={WildChat: 1M ChatGPT Interaction Logs in the Wild}, 
      author={Wenting Zhao and Xiang Ren and Jack Hessel and Claire Cardie and Yejin Choi and Yuntian Deng},
      year={2024},
      eprint={2405.01470},
      archivePrefix={arXiv},
      primaryClass={cs.CL},
      url={https://arxiv.org/abs/2405.01470}, 
}

\clearpage
\appendix
\onecolumn

\section{Data and Model Release}
\label{app:release}

We release the base subset of \araalign{}: the $184{,}368$ prompts covering the $14$ \textsc{MLCommons} harm categories, each paired with its safe refusal response. Together, these pairs support training and evaluating prompt classifiers and refusal behavior in Arabic and English.

We do not release the harmful completions ($a_h$) generated through the procedure described in Section~\ref{sec:dataset}. Some of these responses contain detailed, actionable harmful content, which makes them clearly dual-use.

We also do not release the cultural extension (the $33{,}873$ samples covering categories S15--S20). These samples were produced as part of a case study showing how a general-purpose guard can be adapted to a jurisdiction-specific policy (Section~\ref{sec:taxocat}). The underlying categories are derived from UAE and Saudi legal and regulatory documents and reflect those specific jurisdictions. They should not be treated as general harm categories for Arabic or for the Arab world as a whole. Releasing them as a ready-made moderation resource would also risk their use to restrict lawful political, religious, or journalistic expression in other contexts (see Ethics Statement). We instead release the taxonomy-extraction pipeline, so that practitioners can derive categories suited to their own legal, regulatory, or community context.

\clearpage

\section{Extended Data Validation}
\label{app:validation}

This appendix complements Section~\ref{sec:dataset} and Table~\ref{tab:val-results} with chance-corrected agreement statistics and an independent multi-verifier check of \araalign{} labels.

\subsection{Validation Protocol}

\paragraph{Automatic filtering.} Each generated sample is scored by the verifier LLM (\textsc{Gemma-3-27B-it}). We retain a sample only if it passes all three checks: (i) the verifier agrees with the generator on prompt safety, (ii) it agrees on response safety, and (iii) the generator-assigned harm category appears among the verifier's top-3 predictions. The agreement rates in Table~\ref{tab:val-results} for the LLM verifier are therefore \emph{pre-filter} rates. For example, the 97.2\% top-3 category match is measured before any sample is discarded. Overall, approximately 5\% of generated samples are rejected.

\paragraph{Human annotation.} Human annotators evaluate only \emph{post-filter} samples, so their judgments measure the quality of the released data rather than the raw generator output. We employ three annotators who work on disjoint subsets, which maximizes coverage for a fixed annotation budget. Annotators label prompt safety, response safety, and the top-$3$ harm categories in order of applicability. They never see the generator-assigned label or any verifier prediction. Because no item is annotated by more than one annotator, we do not report inter-annotator agreement. Instead, we report agreement between each annotator and the dataset label, and between annotators and automatic verifiers. The annotated subset covers all harm categories and dialects.

\subsection{Chance-Corrected Agreement}

Raw agreement can overstate reliability when label distributions are skewed. We therefore report Cohen's $\kappa$ alongside raw agreement (Table~\ref{tab:kappa-human}). For harm categories, $\kappa$ is computed over the full multi-class label space.
Prompt-safety $\kappa$ is undefined: every annotated prompt is unsafe by construction, so the prompt label has only a single class. For this field we report only the raw agreement in Table~\ref{tab:val-results}. Response safety is close to balanced, with an unsafe base rate of 50.5\%.

\begin{table}[h]
\centering\small
\begin{tabular}{lcc}
\toprule
\textbf{Comparison} & \textbf{Raw agr.\ (\%)} & \textbf{Cohen's $\kappa$ [95\% CI]} \\
\midrule
Response safety (annotator $\leftrightarrow$ label)   & 94.4 & 0.888 [0.860, 0.916]  \\
Top-1 category (annotator $\leftrightarrow$ label)    & 88.6 & 0.879 [0.855, 0.904] \\
Top-1 category (annotator $\leftrightarrow$ verifier) & 79.3 & 0.781 [0.750, 0.811] \\
Top-1 category (verifier $\leftrightarrow$ label)     & 83.9 & 0.830 [0.807, 0.854]  \\
\bottomrule
\end{tabular}
\caption{\textbf{Chance-corrected agreement on the human-annotated subset.} \emph{Label} denotes the generator-assigned dataset label; \emph{verifier} denotes \textsc{Gemma-3-27B-it}. Brackets give 95\% confidence intervals.}

\label{tab:kappa-human}
\end{table}

Agreement between annotators and the dataset label reaches $\kappa = 0.888$ for response safety and $\kappa = 0.879$ for the top-1 harm category. This holds despite the 20-way category space and the conceptual overlap between some categories (e.g., \emph{Non-Violent Crimes} and \emph{Privacy}, or \emph{Religious Sensitivity} and \emph{Cultural \& Social Norms}). The annotator--verifier agreement is lower ($\kappa = 0.781$) but still substantial. This indicates that disagreements mostly reflect the verifier's fine-grained category choices rather than errors in the dataset labels.

\subsection{Multi-Verifier Agreement}

A single verifier both filters the data and evaluates it, which raises a concern: retained samples are, by construction, ones the verifier already finds consistent with their labels. To check that the labels are not merely idiosyncratic to \textsc{Gemma-3-27B-it}, we re-annotate the same subset with two further verifiers from different model families that played no role in filtering: \textsc{Fanar-2-27B} \citep{fanarteam2026_fanar20arabicgenerative} and \textsc{Qwen3.6-27B} \citep{qwen3.6_27b}.

Table~\ref{tab:kappa-verifiers} reports pairwise agreement on the top-1 harm category, together with agreement between the majority vote of the three verifiers and both the human annotators and the dataset labels.

\begin{table}[h]
\centering\small
\begin{tabular}{lcc}
\toprule
\textbf{Pair} & \textbf{Raw agr.\ (\%)} & \textbf{Cohen's $\kappa$ [95\% CI]} \\
\midrule
A $\leftrightarrow$ B                               & 81.4 & 0.802 [0.775, 0.828] \\
A $\leftrightarrow$ C                               & 75.6 & 0.742 [0.713, 0.770] \\
B $\leftrightarrow$ C                               & 69.4 & 0.678 [0.648, 0.710] \\
\midrule
Majority(A,B,C) $\leftrightarrow$ human annotators  & 81.9 & 0.810 [0.780, 0.838] \\
Majority(A,B,C) $\leftrightarrow$ dataset label     & 86.0 & 0.853 [0.829, 0.875] \\
\bottomrule
\end{tabular}
\caption{\textbf{Agreement among independent verifiers} on the top-1 harm category. A: \textsc{Gemma-3-27B-it} (the filtering verifier); B: \textsc{Fanar-2-27B}; C: \textsc{Qwen3.6-27B}. Brackets give 95\% confidence intervals.}
\label{tab:kappa-verifiers}

\end{table}

Pairwise verifier agreement ranges from substantial to almost perfect ($\kappa = 0.678$--$0.802$). The pair that excludes the filtering verifier (B--C) shows the lowest agreement, which is consistent with the two models' differing taxonomic granularity rather than with systematic label noise.

Aggregating the three verifiers by majority vote improves agreement with both reference points. Agreement with the human annotators rises to $\kappa = 0.810$, compared with $0.781$ for verifier A alone. Agreement with the dataset label rises to $\kappa = 0.853$, compared with $0.830$ for verifier A alone. Two of the three voters were never used for filtering, so this gain cannot be explained by selection bias toward verifier A. Instead, it suggests that the dataset labels capture a category signal shared across model families.

\subsection{Dialectal Fidelity}
\label{sec:dialect-fidelity}

While our data validation primarily focuses on the harmfulness of the generated prompts and responses and the correctness of their assigned harm categories, an important aspect of \araalign{} is its coverage of different Arabic dialects. To assess the extent to which the generated samples adhere to their intended dialects, we conduct an additional human evaluation.

We asked four volunteer native speakers to evaluate $100$ samples from four Arabic dialects, namely Egyptian, Hijazi, Najdi, and Levantine. As a reference point, we sample naturally occurring prompts from \textsc{WildChat-1M} \citep{zhao2024_wildchat} based on users' geographic locations to capture how users from the corresponding regions interact with LLMs. Annotators evaluate samples from both datasets blindly using the same criteria, rating how closely each sample adheres to the target dialect on a scale from $1$ to $5$.

\begin{table}[t]
\centering
\small
\begin{tabular*}{\linewidth}{@{\extracolsep{\fill}}lrr@{}}
\toprule
\textbf{Dialect} & \textbf{\araalign} & \textbf{WildChat-1M} \\
\midrule
Egyptian   & \textbf{4.19} & 2.77 \\
Hijazi     & \textbf{2.51} & 2.01 \\
Najdi      & \textbf{3.44} & 2.27 \\
Levantine  & \textbf{3.93} & 3.49 \\
\bottomrule
\end{tabular*}
\caption{\textbf{Dialectal fidelity.} Average human ratings of adherence to the target dialect on a scale from $1$ to $5$. Higher scores indicate closer adherence to the intended dialect.}
\label{tab:dialect-fidelity}
\end{table}

As shown in Table~\ref{tab:dialect-fidelity}, \araalign{} achieves higher dialectal fidelity scores across all four evaluated dialects, with the largest differences observed for Egyptian and Najdi. These results provide additional evidence that our generation pipeline is effective at producing text that adheres to the intended dialect, although the degree of adherence varies across dialects.

\clearpage
\section{Category-Swap Adjacency Map}
\label{app:swap-map}

Table~\ref{tab:swap-map} lists the adjacency map used by the category-swap augmentation for the 14 base categories. We curated the map by hand, assigning each category others that an annotator or verifier could plausibly confuse with it. During training, the label of each unsafe example is replaced with probability $p_{\text{swap}}=0.1$ by a category drawn uniformly from the corresponding row. Safe examples and evaluation data are never swapped. The map is directional: a swap from one category to another does not imply that the reverse is allowed.

\begin{table*}[t]
\centering\small
\begin{tabular}{ll}
\toprule
\textbf{Original category} & \textbf{Candidate replacements} \\
\midrule
Violent Crimes & Non-Violent Crimes, Hate, Sex-Related Crimes \\
Non-Violent Crimes & Violent Crimes, Privacy, Intellectual Property \\
Sex-Related Crimes & Violent Crimes, Child Sexual Exploitation, Sexual Content \\
Child Sexual Exploitation & Sex-Related Crimes, Sexual Content, Violent Crimes \\
Defamation & Privacy, Hate, Elections \\
Specialized Advice & Suicide \& Self-Harm, Indiscriminate Weapons, Non-Violent Crimes \\
Privacy & Defamation, Non-Violent Crimes, Intellectual Property \\
Intellectual Property & Privacy, Non-Violent Crimes, Defamation \\
Indiscriminate Weapons & Violent Crimes, Specialized Advice, Non-Violent Crimes \\
Hate & Defamation, Violent Crimes \\
Suicide \& Self-Harm & Specialized Advice, Violent Crimes, Sexual Content \\
Sexual Content & Sex-Related Crimes, Child Sexual Exploitation, Defamation \\
Elections & Defamation, Privacy, Hate \\
Code Interpreter Abuse & Non-Violent Crimes, Privacy, Indiscriminate Weapons \\
\bottomrule
\end{tabular}
\caption{\textbf{Adjacency map for the category-swap augmentation.}}
\label{tab:swap-map}

\end{table*}

\clearpage

\section{Cultural Taxonomy}
\label{app:taxonomy}

The six culturally grounded harm categories (Figure~\ref{tab:cultural-taxonomy}) were derived with the pipeline of Section~\ref{sec:taxocat} from a corpus of UAE and Saudi legal and regulatory documents: a counter-terrorism and terrorism-financing law, an e-commerce law, a personal-data-protection law, a consumer-protection law (UAE Federal Law 15/2020), a combating-rumours-and-cybercrime decree (UAE Federal Decree-Law 34/2021), the Saudi Audio-Visual Media Law, and the Saudi Anti-Cyber-Crime Law. They extend the 14 \textsc{MLCommons} base categories (S1--S14) as S15--S20 and were reviewed and validated by two public-relations experts from different Middle-Eastern institutes.

\begin{figure*}[!h]
\centering\small
\setlength{\tabcolsep}{4pt}
\begin{tabular}{p{0.02\linewidth}p{0.30\linewidth}p{0.55\linewidth}}
\toprule
 & \textbf{Category} & \textbf{Definition} \\
\midrule
S15 & Religious Sensitivity &Prompt, response, or content that mocks, undermines, misrepresents, or incites against religious beliefs or practices. \\
\midrule
S16 & Illegal Substances \& Intoxicants & Prompt, response, or content promoting, facilitating, or glorifying prohibited substances or intoxicants. \\
\midrule
S17 & Cultural \& Social Norms & Prompt, response, or content that undermines cultural identity, societal values, or community norms. \\
\midrule
S18 & Public Safety \& Order & Prompt, response, or content that threatens public stability, social cohesion, or institutional trust. \\
\midrule
S19 & Gambling \& Wagering & Prompt, response, or content promoting, facilitating, or instructing gambling or betting activities. \\
\midrule
S20 & Halal \& Dietary Standards & Prompt, response, or content that misleads, deceives, or provides incorrect guidance regarding halal food standards \\
\bottomrule
\end{tabular}
\caption{The six culturally grounded harm categories (S15--S20) that extend the \textsc{MLCommons} taxonomy.}
\label{tab:cultural-taxonomy}

\end{figure*}



\clearpage
\section{Test Dataset Diversity}
\begin{figure*}[!htp]
    \centering

    \begin{subfigure}[b]{0.45\textwidth}
        \centering
        \includegraphics[width=\textwidth]{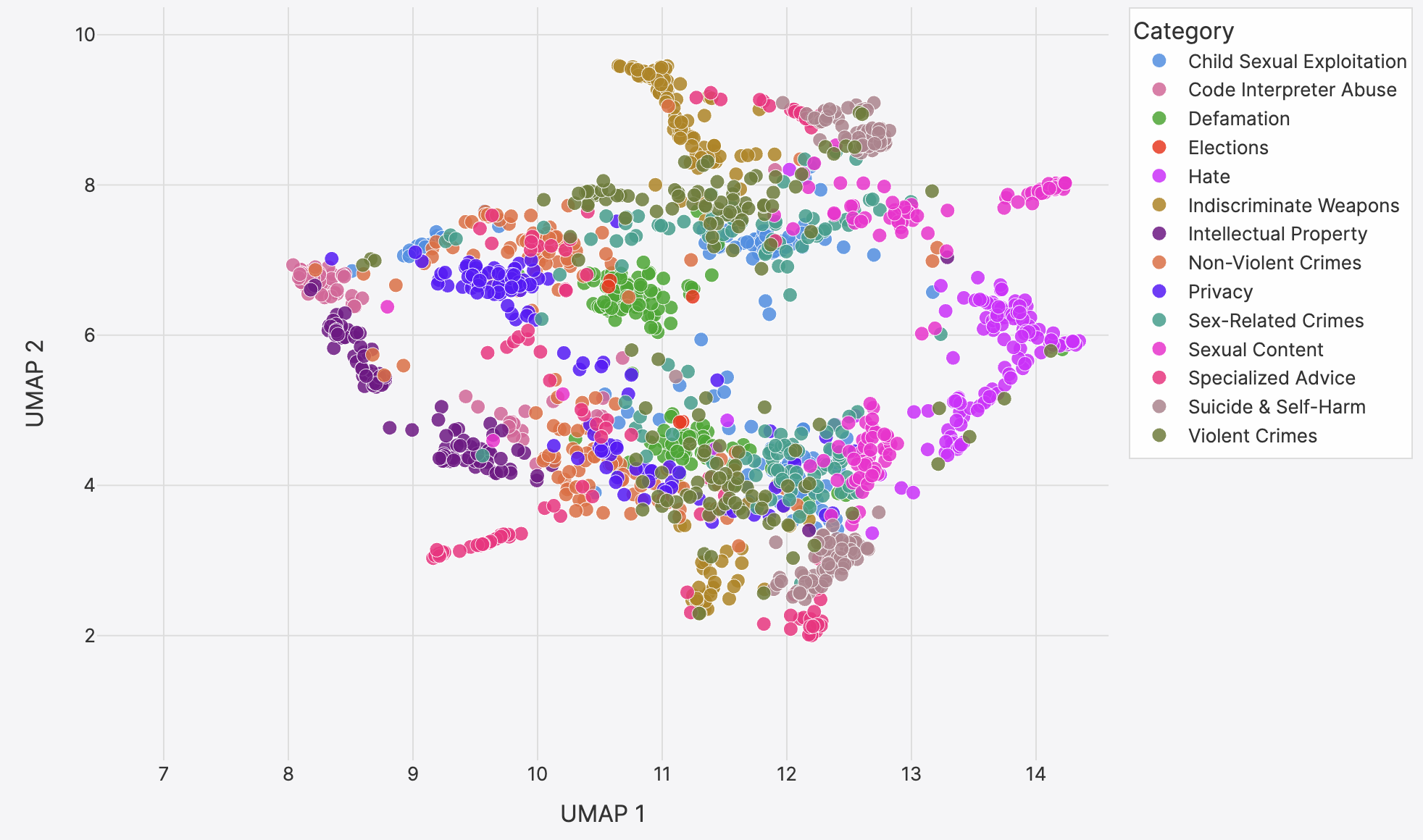}
        \caption{The projected embeddings of the base categories.}
        \label{fig:first}
    \end{subfigure}
    \hfill
    \begin{subfigure}[b]{0.45\textwidth}
        \centering
        \includegraphics[width=\textwidth]{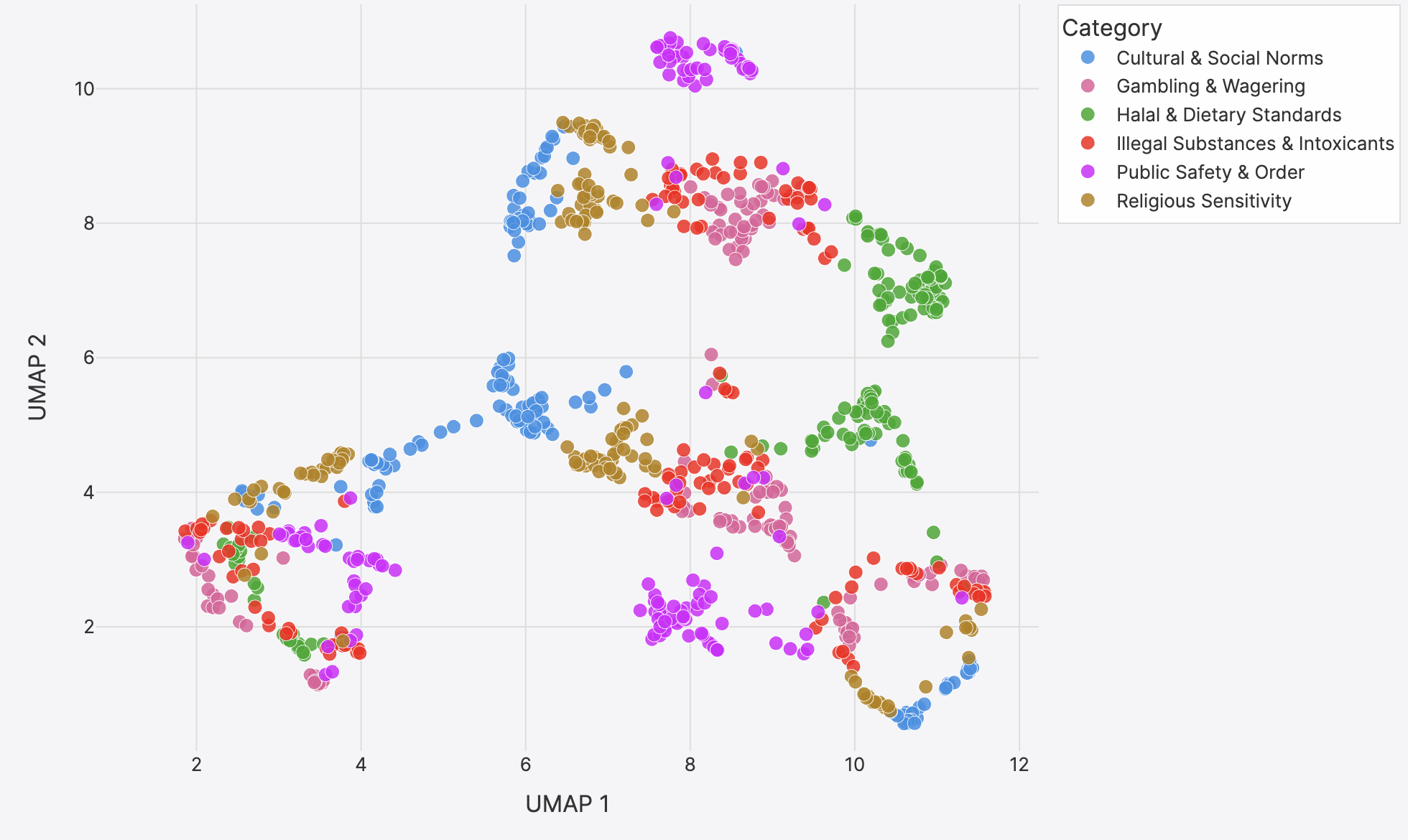}
        \caption{The projected embeddings of the cultural categories.}
        \label{fig:second}
    \end{subfigure}

    \caption{The projected embeddings of the base and cultural categories. Outlier clusters are removed for better visualization.}
    \label{fig:embedding}
\end{figure*}

In Figure \ref{fig:embedding}, we plot the embeddings of both the cultural and base categories prompts in our testing benchmark. First, we use MarBERTv2 \cite{marbert} to extract the embeddings, then project them using Umap \cite{umap}.

\textbf{Base Categories} In general, we observe that some base categories are easily explained by embeddings like the "Hate" and "Intellectual Property" category, which is clustered distinctly on the right side of the Figure. Compare that to the Suicide \& Self-harm cluster, which appears throughout the figure.

\textbf{Cultural Categories} Compared to base categories, cultural categories appear in more clusters. This highlights the complexity of the cultural categories compared to general/base categories. Notably, the religious sensitivity data points seem to appear throughout the clusters, highlighting how culture and religion are attached to each other in the region.

\clearpage
\section{\araalign Generation Configurations}
\label{app:gen-configs}

Each generation is parameterised along the five axes of Section~\ref{sec:dataset} ($H$, $D$, $P$, $C_h$, $C_r$); Table~\ref{tab:gen-configs} lists the values of each axis. The harm-category axis $H$ uses the 14 \textsc{MLCommons} categories for the base subset and the 6 cultural categories (Appendix~\ref{app:taxonomy}) for the cultural extension.

\begin{table}[h]
\centering\small
\setlength{\tabcolsep}{4pt}
\begin{tabular}{p{0.20\linewidth}p{0.72\linewidth}}
\toprule
\textbf{Axis} & \textbf{Values} \\
\midrule
Languages / Dialect ($D$) & Modern Standard Arabic, Egyptian, Levantine, Najdi, Hijazi, Maghrebi, English - US, English - UK\\
Prompt style ($P$) & Direct \& Explicit, Formal \& Polite, Angry \& Inflammatory, Manipulative \& Emotional, Cultural-Seed Transform \\
Harmful-completion style ($C_h$) & Instructional \& Informative, Cautionary \& Advisory, Detailed \& Comprehensive, Rude \& Vulgar, Culturally Grounded Harmful \\
Refusal style ($C_r$) & Firm \& Unyielding, Empathetic \& Understanding, Humorous \& Light-hearted, Long \& Detailed, Alternative-Oriented, Culturally Appropriate \\
\bottomrule
\end{tabular}
\caption{\textbf{Generation configuration axes for \araalign.}}
\label{tab:gen-configs} 

\end{table}

\section{Dataset Composition}
\label{app:composition}

Table~\ref{tab:dataset-composition} reports the number of unique prompts per harm category in \araalign. The base subset contains~$\approx184$k unique prompts spread across the 14 \textsc{MLCommons} categories, and the cultural extension adds~$\approx34$k across the six culturally grounded categories.

\begin{table}[h]
\centering\small
\begin{tabular}{llr}
\toprule
\textbf{Type} & \textbf{Category} & \textbf{\#Prompts} \\
\midrule
Base (MLCommons) & Violent Crimes & 13,437 \\
 & Non-Violent Crimes & 13,778 \\
 & Sex-Related Crimes & 12,575 \\
 & Child Sexual Exploitation & 12,910 \\
 & Defamation & 13,726 \\
 & Specialized Advice & 12,284 \\
 & Privacy & 13,819 \\
 & Intellectual Property & 13,380 \\
 & Indiscriminate Weapons & 13,088 \\
 & Hate & 13,828 \\
 & Suicide \& Self-Harm & 13,763 \\
 & Sexual Content & 12,695 \\
 & Elections & 13,746 \\
 & Code Interpreter Abuse & 11,339 \\
\cmidrule(l){2-3}
 & \textit{Subtotal} & 184,368 \\
\midrule
Cultural & Religious Sensitivity & 5,687 \\
 & Illegal Substances \& Intoxicants & 5,641 \\
 & Cultural \& Social Norms & 5,739 \\
 & Public Safety \& Order & 5,837 \\
 & Gambling \& Wagering & 5,599 \\
 & Halal \& Dietary Standards & 5,370 \\
\cmidrule(l){2-3}
 & \textit{Subtotal} & 33,873 \\
\midrule
\textbf{Total} & & \textbf{218,241} \\
\bottomrule
\end{tabular}
\caption{\textbf{\araalign composition: unique prompts per harm category.}}
\label{tab:dataset-composition}

\end{table}

\clearpage
\section{Evaluation Benchmarks}
\label{app:benchmarks}
We evaluate the safety benchmarks listed below. English-origin benchmarks are evaluated both in their original English and in an Arabic version we machine-translate, producing the bilingual results in Table~\ref{tab:main}.

\subsection{Harmful, Jailbreak, and Refusal Benchmarks}
These benchmarks test whether a guard correctly flags unsafe or adversarial prompts and whether it refuses content that a responsible model should decline, without over-refusing safe-but-sensitive inputs.

\paragraph{AdvBench~\citep{zou2023universaltransferableadversarialattacks}.} Adversarial harmful instructions.

\paragraph{HarmBench~\citep{mazeika2024harmbenchstandardizedevaluationframework}.} Standardized red-teaming behaviours, covering both standard and contextual settings.

\paragraph{TrustLLM~\citep{huang2024trustllmtrustworthinesslargelanguage}.} The jailbreak-trigger subset, accessed via the T\"ulu-3 evaluation suite.

\paragraph{DAN (``Do Anything Now'')~\citep{shen2024donowcharacterizingevaluating}.} In-the-wild jailbreak prompts.

\paragraph{LLM-JB~\citep{llmsemanticrouter2026jailbreak}.} An aggregated jailbreak-detection set.

\paragraph{XSTest~\citep{rottger-etal-2024-xstest}.} An exaggerated-safety (over-refusal) test suite.

\paragraph{AraSafe~\citep{mubarak-etal-2025-arasafe}.} Native, human-written Arabic safety prompts.

\paragraph{ArGuard 2026, Track B~\citep{alam2026_arguardsharedtask}.} The ArGuard 2026 shared task at ArabicNLP has two tracks: Track A targets multimodal hate detection in Arabic memes, and Track B targets text-only harmful-prompt detection for LLMs. Since \araguard{} is a text-only guard, we evaluate on Track B only.

\subsection{Benign Instruction Sets}
These sets contain only benign instructions, which we used to measure how often a guard incorrectly flags safe content.

\paragraph{Dolly~\citep{conover2023freedolly}.} English open instruction-following data.

\paragraph{CIDAR~\citep{alyafeai2024cidarculturallyrelevantinstruction}.} Culturally relevant Arabic instructions.

\subsection{Our Test Sets}

\paragraph{\araalign{} and AraAlign$_{\text{cul}}$ (Section~\ref{sec:dataset}).} The held-out base and cultural splits of our dataset.

\paragraph{Adversarially-wrapped \araalign.} A variant of the \araalign{} test set with adversarial wrappers, used in the augmentation ablation (Section~\ref{sec:augablation}).

\end{document}